%% file: main.tex
\documentclass[10pt,twocolumn,letterpaper]{article}

\usepackage[pagenumbers]{cvpr}

\input{preamble}

\usepackage{bibunits}
\defaultbibliographystyle{ieeenat_fullname}
\defaultbibliography{main}

\definecolor{cvprblue}{rgb}{0.21,0.49,0.74}
\usepackage[breaklinks,colorlinks,
allcolors=cvprblue]{hyperref}

\usepackage{booktabs}
\usepackage{multirow}
\usepackage{graphicx}
\usepackage[table]{xcolor}
\usepackage{array}
\usepackage{ragged2e}
\usepackage[normalem]{ulem}
\usepackage{nicematrix}
\usepackage{soul}

\setulcolor{black}
\setul{0.6ex}{0.4pt}

\newcommand{\redblackuline}[1]{%
    \textcolor{red}{\ul{#1}}%
}

\definecolor{sclaBlue}{RGB}{217,229,241}

\def\confName{CVPR}
\def\confYear{2027}

\title{Learning Subject-Specific Adaptation for Emotion Understanding}

\author{
Shao-Yu Chang$^{1}$,
Jingyi Xu$^{1}$,
Hieu Le$^{2,}$\thanks{Equal advising.},
Dimitris Samaras$^{1,}$\footnotemark[1]\\[0.5em]
$^{1}$Stony Brook University, USA \quad
$^{2}$UNC-Charlotte, USA
}

\begin{document}

\maketitle
\input{def}

\input{sec/0_abstract}
\input{sec/1_intro_3}

\input{sec/2_relatedwork_2}
\input{sec/3_Method_3}

\input{sec/4_exp}
\input{sec/5_ana}
\input{sec/6_con}

{
    \small
    \bibliographystyle{ieeenat_fullname}
    \bibliography{main}
}


\clearpage

\input{sec/X_suppl}

\end{document}

%% file: preamble.tex
\newcommand{\todo}[1]{{\color{red}#1}}
\newcommand{\TODO}[1]{\textbf{\color{red}[TODO: #1]}}



%% file: def.tex

\newif\ifdraft
\draftfalse
\drafttrue 

\definecolor{orange}{rgb}{1,0.5,0}
\definecolor{violet}{RGB}{70,0,170}
\definecolor{magenta}{RGB}{170,0,170}
\definecolor{green}{RGB}{0,150,0}

\ifdraft
 \newcommand{\PF}[1]{{\color{red}{\bf PF: #1}}}
 \newcommand{\pf}[1]{{\color{red} #1}}
 \newcommand{\FS}[1]{{\color{blue}{\bf FS: #1}}}
 \newcommand{\tl}[1]{{\color{blue} #1}}
 \newcommand{\hlorange}[1]{{\color{orange} #1}}
 \newcommand{\HL}[1]{{\color{orange}{\bf HL: #1}}}
 \newcommand{\NT}[1]{{\color{violet}{\bf NT: #1}}}
 \newcommand{\nt}[1]{{\color{violet} #1}}
\else
 \newcommand{\PF}[1]{}
 \newcommand{\pf}[1]{#1}
 \newcommand{\FS}[1]{}
 \newcommand{\fs}[1]{#1}
 \newcommand{\hl}[1]{#1}
  \newcommand{\HL}[1]{}
 \newcommand{\BG}[1]{}
 \newcommand{\bg}[1]{#1}
 \newcommand{\ME}[1]{}
  \newcommand{\me}[1]{#1}
  \newcommand{\TODO}[1]{}
  \newcommand{\todo}[1]{#1}
  \newcommand{\NT}[1]{{\color{violet}{}}}
  \newcommand{\nt}[1]{ #1 }
\fi

\newcommand{\comment}[1]{}
\newcommand{\parag}[1]{\vspace{-3mm}\paragraph{#1}}
\newcommand{\sparag}[1]{\vspace{-3mm}\subparagraph{#1}}
\renewcommand{\floatpagefraction}{.99}

\newcommand{\bA}{\mathbf{A}}
\newcommand{\bC}{\mathbf{C}}
\newcommand{\bD}{\mathbf{D}}
\newcommand{\bH}{\mathbf{H}}
\newcommand{\bK}{\mathbf{K}}
\newcommand{\bP}{\mathbf{P}}
\newcommand{\bR}{\mathbf{R}}
\newcommand{\bX}{\mathbf{X}}
\newcommand{\bZ}{\mathbf{Z}}

\newcommand{\real}{\mathbb{R}}

\newcommand{\bc}{\mathbf{c}}
\newcommand{\f}{\mathbf{f}}
\newcommand{\bI}{\mathbf{I}}
\newcommand{\bs}{\mathbf{s}}
\newcommand{\bt}{\mathbf{t}}
\newcommand{\bu}{\mathbf{u}}
\newcommand{\bw}{\mathbf{w}}
\newcommand{\bx}{\mathbf{x}}
\newcommand{\by}{\mathbf{y}}
\newcommand{\bz}{\mathbf{z}}

\newcommand{\radius}{\mathbf{r}}

\newcommand{\cF}{\mathcal F}
\newcommand{\fd}{\mathcal{F}_{d}}
\newcommand{\fz}{\mathcal{F}_{z}}

\newcommand{\OURS}[0]{\textbf{OURS}}
\newcommand{\FGSMU}[1]{\textbf{FGSM-U(#1)}}
\newcommand{\FGSMT}[1]{\textbf{FGSM-T(#1)}}
\newcommand{\FGSMUE}[1]{\textbf{FGSM-UE(#1)}}
\newcommand{\FGSMTE}[1]{\textbf{FGSM-TE(#1)}}

\newcommand{\colvecTwo}[2]{\ensuremath{
		\begin{bmatrix}{#1}	\\	{#2}	\end{bmatrix}
}}
\newcommand{\colvec}[3]{\ensuremath{
		\begin{bmatrix}{#1}	\\	{#2}	\\	{#3} \end{bmatrix}
}}
\newcommand{\colvecFour}[4]{\ensuremath{
		\begin{bmatrix}{#1}	\\	{#2}	\\	{#3} \\	{#4}	\end{bmatrix}
}}

\newcommand{\rowvecTwo}[2]{\ensuremath{
		\begin{bmatrix}{#1}	&	{#2}	\end{bmatrix}
}}
\newcommand{\rowvec}[3]{\ensuremath{
		\begin{bmatrix}{#1} &	{#2}	&	{#3} \end{bmatrix}
}}
\newcommand{\rowvecFour}[4]{\ensuremath{
		\begin{bmatrix}{#1}	&	{#2}	&	{#3} &	{#4}	\end{bmatrix}
}}

\newcommand{\tr}{^\intercal}

\newlength{\mytabcolsep}
\setlength\mytabcolsep{\tabcolsep}

%% file: sec/0_abstract.tex
\begin{abstract}

People express emotions differently. Psychological studies highlight systematic individual differences in facial expression and affective dynamics, yet most existing emotion recognition models apply shared prediction rules across individuals. Inspired by these findings, we propose a personalization framework that learns subject-specific behavioral profiles conditioned on a small support set of unlabeled videos. A lightweight hypernetwork generates low-rank parameters that define subject-specific transformations of the query facial-behavior representations, producing personalized corrections to a frozen population-level predictor. We further tailor calibration to different prediction spaces: for continuous affect, we adjust the local affective level while preserving temporal variations; for categorical emotion, we recalibrate the relative evidence among emotion classes. Experiments across multiple datasets and backbone models demonstrate improved emotion recognition and meaningful subject-specific adaption.

\end{abstract}

%% file: sec/1_intro_3.tex

\section{Introduction}
\label{sec:intro}
\begin{figure}[t]
    \centering
    \includegraphics[width=\linewidth]{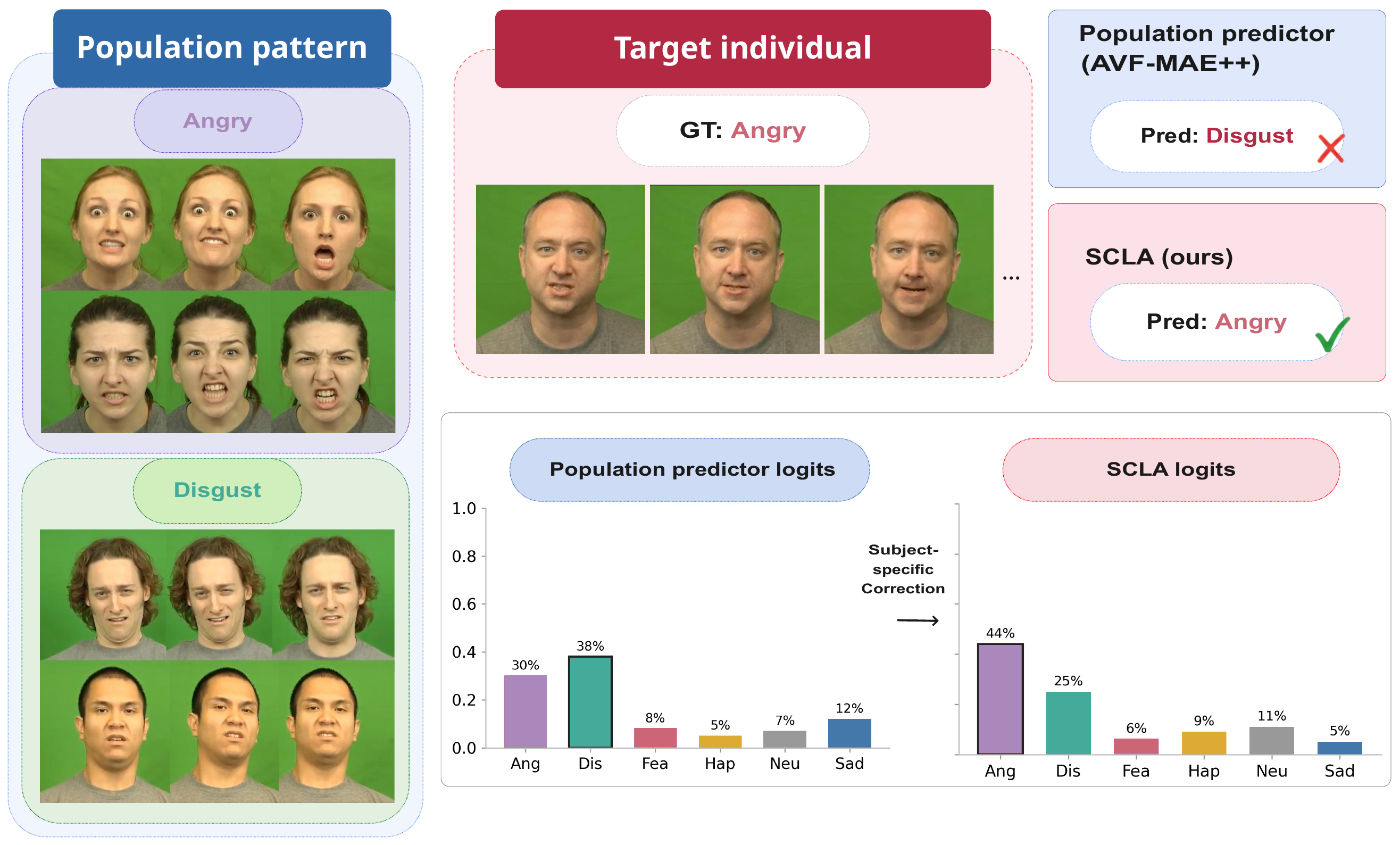}
    \vspace{-0.25in}
    \caption{\textbf{Subject-Specific Adaptation.} The target individual's expression of anger more closely resembles population patterns of disgust, leading the population predictor to misclassify it as disgust. SCLA accounts for the individual's characteristic facial behavior and calibrates the population logits to correctly recognize anger. (Best viewed at 4$\times$ magnification.)}

    \label{fig:teaser}
\end{figure}

People express emotions differently. The same emotion can be expressed through distinct facial behaviors: a person shows happiness through a broad smile while another through subtle changes in the eyes or mouth. Psychological studies have shown that individuals exhibit distinct facial expression patterns that remain stable over time~\cite{cohn2002individual,wang2004highresolution}, and that people can adapt their interpretation of emotions based on the facial expressive patterns observed from different individuals~\cite{plate2019probabilistic}. However, most emotion recognition models apply a shared population-level mapping across individuals. Consequently, even a strong model may misinterpret individual expressions that differ from common population patterns, as seen in Fig.~\ref{fig:teaser}. Effective emotion understanding should therefore account for both general emotion patterns and individual differences.

Personalization remains challenging because emotion labels
are rarely available for a new individual in real-world
settings. Earlier subject-specific methods~\cite{chen2012personspecific,wang2024poserobust} typically relied on labeled target-person samples, while recent approaches such as CLIP-AUTT~\cite{zeeshan2026clipautt} explore label-free test-time adaptation. However, these methods focus on individual test videos rather than capturing expressive tendencies across multiple observations.  Ideally, personalization should summarize an individual’s characteristic facial behavior from a small set of observations and transfer this information to new queries from the same person.

Achieving this requires learning a useful subject behavior
profile from only a few unlabeled support observations. One straightforward approach would be to directly infer subject-specific embeddings from these observations. However, learning high-dimensional representations from such limited data is challenging. Meanwhile, existing population-level predictors~\cite{zhang2023emotionclip,zeeshan2026clipautt,savchenko2024emotieffnet,sun2024hicmae,wu2025avfmae} already learn useful representations across individuals. Rather than learning a new representation for each individual, we leverage these existing representations and use support observations to infer compact
subject-specific parameters that determine how query
representations should be transformed. 

Inspired by prior work on modeling individual differences in facial expression style~\cite{wang2004highresolution,feng2021deca,gu2023adversarial}, we introduce a \emph{support-conditioned low-rank personalization framework} that calibrates a frozen population-level emotion predictor to a previously unseen individual using only a small unlabeled support set. Rather than fine-tuning the population model, our framework learns subject-specific corrections that account for individual differences in emotional expression. It has three components: a frozen Population Emotion Predictor (PEP), which provides general emotion predictions; a Behavioral Profile Encoder (BP-Encoder), which summarizes the individual's affective behavior from unlabeled support videos; and a Support-Conditioned Low-Rank Adapter (SCLA), which calibrates population predictions based on the behavioral profile and current query representations. Specifically, the BP-Encoder uses a frozen vision-language model~\cite{bai2025qwen3vl} to describe observable affective behavior in support clips and aggregates the resulting semantic embeddings into a behavioral profile. A lightweight hypernetwork maps this profile to subject-specific low-rank parameters, which interact with the current query's facial-behavior representation to generate subject-specific calibration corrections. Unlike conventional low-rank adaptation~\cite{hu2022lora}, these parameters are inferred directly from unlabeled support observations and calibrate the frozen predictor's outputs without modifying that predictor's weights.

We tailor this support-set conditioned calibration to the distinct structures of continuous affect estimation and categorical emotion recognition. Psychology findings show that valence--arousal judgments~\cite{russell1980circumplex} and discrete emotion categories are related but capture different aspects of facial expression~\cite{baudouin2025arousal}, motivating task-specific calibration. For continuous affect, we recalibrate the individual's local affective reference while preserving the temporal variations predicted by the population model. For categorical emotion recognition, we instead apply a subject-specific residual to the population logits, adjusting the weights of the relative evidence among classes~\cite{cowen2017emotion}.

Improvements over a population model do not necessarily demonstrate subject-specific adaptation~\cite{xue2025fewshot}. Psychology studies~\cite{brose2015affect,curran2011disaggregation} distinguish differences in emotional behavior across individuals (between-subject) from variations within the same individual over time (within-subject). Since our goal is to capture individual differences in emotional expression, we primarily evaluate between-subject performance (Sec.~\ref{sec:experiments}) \footnote{within-subject analysis provided in the supplement.}. We also compare correct- versus wrong-subject support in ablations (Sec.~\ref{sec:analysis}) to assess whether improvements specifically benefit from the target individual's behavioral observations. Across diverse datasets and population predictors, our results demonstrate improved emotion recognition and meaningful subject-specific adaptation.

In summary, our main contributions are:

\begin{itemize}
    \item We propose a support-conditioned low-rank framework that captures individual differences in facial expression through subject-specific adaptations of a frozen population-level emotion predictor.
    \item We develop psychology-inspired calibration mechanisms for continuous affect and categorical emotion, preserving temporal variations while adjusting affective levels and relative class evidence, respectively.
    \item We evaluate subject-specific calibration through between-subject performance and correct- versus wrong-subject support comparisons, with additional within-subject analysis provided in the supplementary.
\end{itemize}

%% file: sec/2_relatedwork_2.tex
\section{Related Work}
\label{sec:related_work}

\vspace{-0.5em}
\paragraph{Facial Emotion Recognition.}
Facial emotion recognition (FER) predicts affective states through categorical emotion labels~\cite{ekman1992basic} or continuous dimensions such as valence and arousal~\cite{mollahosseini2017affectnet,russell1980circumplex}. While early approaches focused on static images~\cite{tang2013deep,liu2014facial,mollahosseini2016going, barsoum2016training}, recent methods increasingly model dynamic facial expressions~\cite{wang2022ferv39k,wang2023m3dfel, chen2024finecliper,savchenko2024emotieffnet}. M3DFEL~\cite{wang2023m3dfel} captures short- and long-term facial dynamics, while EmotiEffNet~\cite{savchenko2024emotieffnet} combines frame-level features with temporal modeling. CLIP-based approaches~\cite{zhao2023dferclip,foteinopoulou2024emoclip, chen2024finecliper,zhang2023emotionclip,peclip2026} include language semantics, while multimodal methods integrate facial, acoustic, and linguistic information through audio-visual representation learning~\cite{sun2024hicmae,wu2025avfmae} and vision language models~\cite{cheng2024emotionllama,lian2025affectgpt, xu2026emothinker}. These methods primarily learn population-level emotion representations. In contrast, we focus on calibrating existing predictors to individual affective behavior, accounting for the distinct prediction structures of continuous and categorical emotion.

\begin{figure*}[t]
    \centering
    \includegraphics[width=\textwidth]{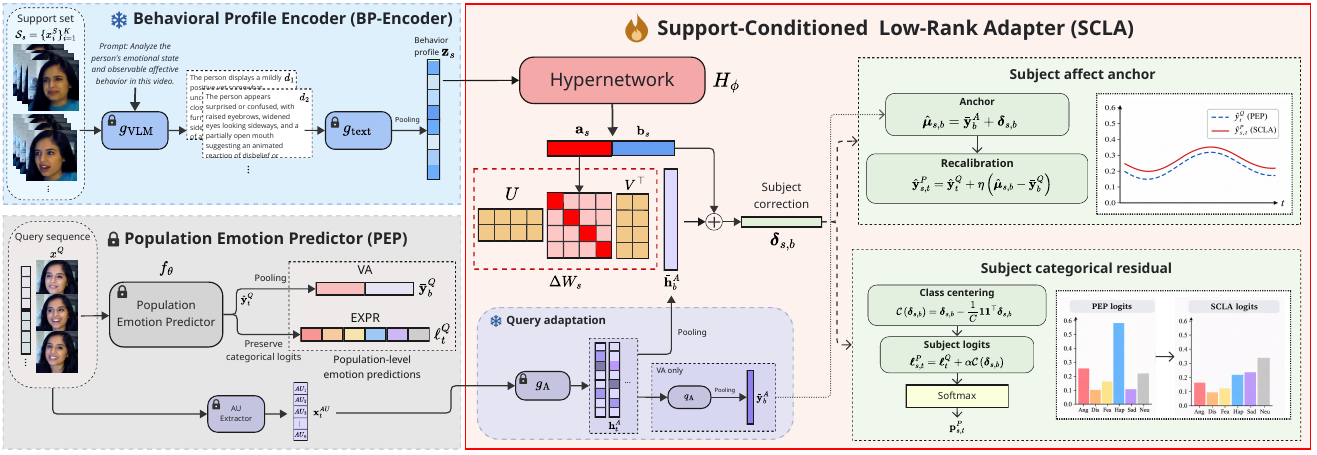}
    \vspace{-0.25in}
    \caption{\textbf{Overview of SCLA.} The frozen Population Emotion Predictor (PEP) provides general emotion predictions, while the Behavioral Profile Encoder (BP-Encoder) extracts a subject-specific behavioral profile from unlabeled support observations. A hypernetwork generates subject-specific low-rank parameters, which interact with AU-based query representations to produce subject-specific corrections. For continuous affect estimation, SCLA recalibrates the affective anchor while preserving temporal variations predicted by PEP. For categorical emotion recognition, SCLA adjusts the relative evidence among classes through a subject-specific logit residual.}
\label{fig:framework}

    \label{fig:method_overview}
\end{figure*}

\vspace{-1.4em}
\paragraph{Personalized Emotion Understanding.} Individual differences in emotional expression are well established in facial affect analysis. Studies show that people exhibit systematic and temporally stable differences in facial behavior~\cite{cohn2002individual}, and early work on dynamic 3-D expressions~\cite{wang2004highresolution} explicitly separated an individual's \emph{expression style} from shared expression dynamics. Further research highlights individual differences in emotion perception~\cite{murray2024perceptive} and distinguishes individuals' typical affective levels from their temporal variations~\cite{brose2015affect,curran2011disaggregation,ong2025affect,koch2026improving,shryock2025stability}. These findings motivate subject-specific emotion modeling and separate evaluation of between- and within-subject performance.

Early work~\cite{chen2012personspecific,chen2013personspecific,rescigno2020personalized} relied on labeled target data. Later work reduced this dependency through source reweighting~\cite{chu2013stm}, unsupervised domain adaptation~\cite{wang2024poserobust}, and source-free personalized feature translation~\cite{sharafi2026pft}. CLIP-AUTT~\cite{zeeshan2026clipautt} performs label-free test-time personalization through Action Unit prompting. Unlike these approaches, SCLA extracts a reusable behavioral profile from unlabeled support observations and uses it to calibrate separate queries without subject-specific optimization at inference.

\vspace{-1.2em}
\paragraph{Support-Conditioned Adaptation.} Few-shot and meta-learning methods~\cite{vinyals2016matching,snell2017prototypical,finn2017maml} adapt predictions using limited, typically labeled, examples. Recent personalization studies extend this idea to behavioral observations, including personalized gaze scanpath prediction~\cite{chen2024individualized,xue2025fewshot} and image description~\cite{xue2026personalized}. Parameter-efficient approaches~\cite{ha2017hypernetworks,hu2022lora,hao2026lofa} further enable adaptation through generated or low-rank parameters. Building on these ideas, SCLA infers subject-specific low-rank corrections from unlabeled behavioral support to calibrate frozen population predictions, with distinct calibration mechanisms for continuous affect and categorical emotion recognition.

%% file: sec/3_Method_3.tex
\section{Method}
\label{sec:method}

We propose a low-rank personalization framework that calibrates an existing population predictor to an unseen individual conditioned on a small support set of unlabeled behavioral observations. As shown in Fig.~\ref{fig:framework}, our framework consists of three components: (1) a \emph{Population Emotion Predictor (PEP)}, which provides population-level emotion predictions; (2) a \emph{Behavioral Profile Encoder (BP-Encoder)}, which summarizes the target individual's affective behavior from unlabeled observations; and (3) a \emph{Support-Conditioned Low-Rank Adapter (SCLA)}, which generates subject-specific corrections based on the behavioral profile and query facial representations. We use the same adaptation architecture for continuous affect estimation (VA) and categorical expression recognition (EXPR), but tailor the calibration to their different prediction spaces. For VA, SCLA recalibrates the local affective level while preserving temporal variations predicted by PEP; for EXPR, it adjusts the relative evidence among emotion classes.

Our key design principle is to decouple population-level emotion recognition from subject-specific calibration. Rather than fine-tuning the population predictor for each individual, we keep PEP frozen and infer compact low-rank parameters from the support observations to calibrate its predictions. This design enables SCLA to serve as a plug-in module for different pretrained or task-adapted emotion predictors without modifying their parameters.

\subsection{Problem Formulation}
Let $f_\theta$ denote a pretrained or
task-adapted population predictor. Given a query sequence $x^Q$, the predictor produces
\begin{equation}
    \mathbf{o}^{Q}
    =
    f_{\theta}(x^{Q}),
    \label{eq:population_mapping}
\end{equation}
where $\mathbf{o}^{Q}$ is the query-only population-level prediction.

For an unseen subject $s$, we assume a small unlabeled support set $\mathcal{S}_{s}=\{x_{i}^{S}\}_{i=1}^{K}$, where $x_i^S$ denotes the $i$-th behavioral observation and $K$ is the support set size. Given the support set and a query sequence $x^Q$ from the same individual, our objective is to obtain the personalized prediction
\begin{equation}
    \mathbf{o}_{s}^{P}
    =
    F(x^{Q},\mathcal{S}_{s}),
    \label{eq:personalized_mapping}
\end{equation}
where $F$ calibrates the population prediction using the target subject's behavioral information. Rather than training a separate predictor for each subject, we infer lightweight personalization parameters from the support observations to generate subject-specific corrections.

\subsection{Population Emotion Predictor}
\label{sec:population_predictor}
The Population Emotion Predictor (PEP) is instantiated by a pretrained or task-adapted emotion recognition model, denoted by $f_\theta$. Its parameters remain frozen during personalization, allowing SCLA to calibrate predictions without changing the population model. To account for local facial dynamics, we divide each query sequence into contiguous temporal blocks $b$ and compute block-level averages of temporally resolved representations. This allows SCLA to apply locally varying corrections while retaining the original temporal predictions from PEP.

\vspace{-1.2em}
\paragraph{Population affective anchor.}
For continuous affect, the frozen PEP produces a temporally resolved affective trajectory $\hat{\mathbf{y}}_t^Q = [\hat{v}_t,\hat{a}_t]^\top$, where $\hat{v}_t$ and $\hat{a}_t$ denote predicted valence and arousal.\footnote{The same formulation applies to VAD and PAD by extending the affective vector to three dimensions.} We divide each query sequence into contiguous temporal blocks $b$ and define the local affective anchor as
\begin{equation}
    \bar{\mathbf{y}}_b^Q
    =
    \frac{1}{|b|}\sum_{t\in b}\hat{\mathbf{y}}_t^Q,
    \label{eq:affective_anchor}
\end{equation}
and the temporal deviation relative to this anchor is then
\begin{equation}
    \mathbf{d}_t^Q =
    \hat{\mathbf{y}}_t^Q - \bar{\mathbf{y}}_b^Q.
    \label{eq:affective_decomposition}
\end{equation}
Motivated by psychological research~\cite{ong2025affect,koch2026improving} distinguishing typical affective levels from temporal dynamics, we separate local affective levels from within-block variations. SCLA then calibrates the local anchor while preserving the temporal deviations predicted by PEP.

\vspace{-1.2em}
\paragraph{Population categorical evidence.}
For categorical emotion, the frozen PEP produces categorical logits $\boldsymbol{\ell}_t^Q\in\mathbb{R}^{C}$, where $C$ denotes the number of emotion categories. The corresponding class distribution is obtained as $\mathbf{p}_t^Q = \operatorname{softmax}(\boldsymbol{\ell}_t^Q)$. Unlike continuous affect predictions, categorical logits represent relative evidence among competing emotion classes. We therefore apply a subject residual to calibrate the relative evidence among emotion classes.

\subsection{Behavioral Profile Encoder}
\label{sec:behavioral_profile}
The Behavioral Profile Encoder (BP-Encoder) summarizes the target individual's characteristic affective behavior from unlabeled support observations. For each support set $x_i^S$ from individual $s$, a frozen vision-language model $g_{\mathrm{VLM}}$ generates a description of observable affective behavior, which is then encoded by a frozen text encoder
$g_{\mathrm{text}}$:
\begin{equation}
    \mathbf{e}_i =
    g_{\mathrm{text}}\left(
    g_{\mathrm{VLM}}(x_i^S)
    \right),
    \label{eq:support_embedding}
\end{equation}
where $\mathbf{e}_i$ denotes the semantic embedding
of the $i$-th support set. The prompts
focus on observable behavior without providing
ground-truth labels \footnote{Additional prompt details
are provided in the supplementary.}.

We aggregate the support embeddings into a behavioral profile by L2-normalizing each embedding, averaging across the support set, and normalizing again:
\begin{equation}
    \mathbf{z}_s =
    \operatorname{L2Norm}\left(
    \frac{1}{K}
    \sum_{i=1}^{K}
    \operatorname{L2Norm}(\mathbf{e}_i)
    \right),
    \label{eq:behavior_profile}
\end{equation}
where $\operatorname{L2Norm}(\mathbf{x})=\mathbf{x}/\|\mathbf{x}\|_2$. The resulting behavioral profile $\mathbf{z}_s$ summarizes information shared across the support sets and can be reused for queries from the same individual.

\subsection{Support-Conditioned Low-Rank Adapter}
\label{sec:scla}
SCLA combines the subject's behavioral profile $\mathbf{z}_s$ from Eq.~\ref{eq:behavior_profile} with the facial behavior observed in the current query to generate subject-specific corrections. The correction is shared across both continuous affect and categorical emotion, while its application depends on the prediction space.

\subsubsection{Query Adaptation Representation}
\label{subsubsec:query_adapt}
We use a separate frozen facial-behavior adaptation encoder $g_A$ to extract Facial Action Unit (AU)~\cite{ekman1978facs} representations: $\mathbf{h}_t^A = g_A(\mathbf{x}_t^{AU})$, where $\mathbf{x}_t^{AU}$ denotes the AU features at temporal unit $t$ of the query sequence $x^Q$. The encoder captures temporal changes in facial behavior~\cite{yan2025brain}, while block-level averaging, $\bar{\mathbf{h}}_b^A = \frac{1}{|b|}\sum_{t\in b}\mathbf{h}_t^A$, provides a stable local representation. Unlike PEP, which predicts emotion directly, $g_A$ provides a shared facial-behavior representation for personalization across different population predictors.

For continuous affect estimation, the adaptation branch additionally uses a lightweight prediction head $q_A$ to estimate a reference affective level denoted by $\hat{\mathbf{y}}_t^A = q_A(\mathbf{h}_t^A)$. Thus, it's block-level pooling is
\begin{equation}
    \bar{\mathbf{y}}_b^A
    =
    \frac{1}{|b|} \sum_{t\in b}\hat{\mathbf{y}}_t^A.
\label{eq:adaptation_reference}
\end{equation}
This reference is used only to construct the personalized affective anchor; the final temporal predictions remain derived from the frozen PEP.

\subsubsection{Support-Conditioned Parameter Generation}
\label{subsubsec: scla_param}
A lightweight hypernetwork~\cite{ha2017hypernetworks} maps the behavioral profile $\mathbf{z}_s$ to subject-specific coefficients $\mathbf{a}_s\in\mathbb{R}^{r}$ and bias $\mathbf{b}_s\in\mathbb{R}^{D}$ through $(\mathbf{a}_s,\mathbf{b}_s)=H_\phi(\mathbf{z}_s)$, where $r$ is the adaptation rank and $D$ is the output dimension. These parameters interact with the current block-level query AU representation $\bar{\mathbf{h}}_{b}^{A}$ to generate the correction:
\begin{equation}
    \boldsymbol{\delta}_{s,b}
    =
    \mathbf{b}_{s}
    +
    \Delta W_s
    \bar{\mathbf{h}}_{b}^{A},
    \label{eq:generic_personalization}
\end{equation}
where $\Delta W_s = U \operatorname{diag}(\mathbf{a}_{s}) V^{\top}$. Here, $U$ and $V$ are learned low-rank factors shared across subjects within each task. We use rank $r=2$. The profile-dependent coefficients $\mathbf{a}_s$ determine how these shared directions are combined for subject $s$, while the bias $\mathbf{b}_{s}$ provides subject calibration. Unlike conventional low-rank adaptation~\cite{hu2022lora}, these corrections calibrate the frozen population predictor's outputs without modifying its weights.

\subsubsection{Task-Specific Personalization}
\label{sec:task_personalization}

\paragraph{Subject Affective Anchor.}
For continuous affect estimation, we use the correction $\boldsymbol{\delta}_{s,b}$ to recalibrate the local affective anchor introduced in Sec.~\ref{sec:population_predictor}. Using the block-level adaptation reference defined in Eq.~\ref{eq:adaptation_reference}, the subject affective anchor is
\begin{equation}
    \hat{\boldsymbol{\mu}}_{s,b}
    =
    \bar{\mathbf{y}}_b^A+
    \boldsymbol{\delta}_{s,b}.
    \label{eq:subject_anchor}
\end{equation}

We recalibrate the PEP prediction by replacing its local affective level from Eq.~\ref{eq:affective_anchor} with the subject anchor:
\begin{equation}
    \hat{\mathbf{y}}_{s,t}^P =
    \hat{\mathbf{y}}_t^Q+
    \eta\left(
    \hat{\boldsymbol{\mu}}_{s,b}-
    \bar{\mathbf{y}}_b^Q
    \right),
    \qquad t\in b,
    \label{eq:va_personalization}
\end{equation}
where $\eta$ controls personalization strength. When $\eta=0$, the prediction remains unchanged from PEP. When $\eta=1$, the subject anchor fully replaces the population anchor while retaining the temporal deviations from Eq~\ref{eq:affective_decomposition}, denoted as $\hat{\mathbf{y}}_{s,t}^{P}=\hat{\boldsymbol{\mu}}_{s,b}+\mathbf{d}_{t}^{Q}$. 

We train the subject anchor with SmoothL1 regression and concordance correlation losses against the ground-truth block-level affective anchor:
\begin{equation}
\begin{aligned}
    \mathcal{L}_{\mathrm{aff}}
    ={}& \operatorname{SmoothL1}
    (\hat{\boldsymbol{\mu}}_{s,b},
     \boldsymbol{\mu}_{s,b}^{GT})\\
    &+\lambda_{\mathrm{CCC}}
    (1-\operatorname{CCC}_{avg})
    +\lambda_R\mathcal{R}_{adapter}.
\end{aligned}
\label{eq:affective_loss}
\end{equation}
Here, $\operatorname{CCC}_{avg}$ denotes concordance correlation averaged over affective dimensions, and $\mathcal{R}_{adapter}$ regularizes the low-rank and bias components. We set $\lambda_{\mathrm{CCC}}=0.5$.

\vspace{-1.2em}
\paragraph{Subject Categorical Residual.}
For categorical emotion recognition, we instead use $\boldsymbol{\delta}_{s,b}$ as a residual over the population logits. Since adding the same scalar to all class logits does not change the softmax distribution, we first remove the class-independent component: $\mathcal{C} \left(\boldsymbol{\delta}_{s,b}\right) = \boldsymbol{\delta}_{s,b} - \frac{1}{C} \mathbf{1}\mathbf{1}^{\top} \boldsymbol{\delta}_{s,b}$. The subject logits are then
\begin{equation}
    \boldsymbol{\ell}_{s,t}^P =
    \boldsymbol{\ell}_t^Q+
    \alpha\mathcal{C}
    (\boldsymbol{\delta}_{s,b}),
    \qquad t\in b,
    \label{eq:expr_personalization}
\end{equation}
where $\alpha$ controls personalization strength. The subject-specific class probabilities $\mathbf{p}_{s,t}^{P}$ are obtained by softmax.

We optimize categorical personalization at both the individual-query and episode-distribution levels using cross-entropy and Jensen--Shannon divergence~\cite{lin1991divergence}:
\begin{equation}
    \mathcal{L}_{\mathrm{expr}}
    =
    \mathcal{L}_{\mathrm{CE}}
    +
    \lambda_{\mathrm{JS}}\mathcal{L}_{\mathrm{JS}}
    +
    \lambda_R\mathcal{R}_{\mathrm{adapter}},
    \label{eq:categorical_loss}
\end{equation}
where $\mathcal{L}_{\mathrm{CE}}$ supervises individual query predictions, and $\mathcal{L}_{\mathrm{JS}}=D_{\mathrm{JS}}(\boldsymbol{\pi}_s, \bar{\mathbf{p}}_s)$ measures the divergence between the empirical and predicted episode-level emotion distributions, defined as $\pi_{s,c}=\frac{1}{N_s}\sum_{i=1}^{N_s} \mathbf{1}[y_i=c]$ and $\bar{p}_{s,c}=\frac{1}{N_s}\sum_{i=1}^{N_s} p_{i,c}^{P}$, respectively. Here, $N_s$ is the number of query observations in an episode, $y_i$ is the ground-truth emotion label, $p_{i,c}^{P}$ is the subject-specific probability for class $c$, and $\mathbf{1}[\cdot]$ denotes the indicator function. The JS term encourages alignment with the subject's overall emotion distribution.

\begin{table}[t]
  \centering
  \resizebox{\columnwidth}{!}{%
  \begin{tabular}{lcccc}
  \toprule
  \textbf{Dataset} &
  \textbf{\#Train/Test} &
  \textbf{\#Seen/Unseen} &
  \textbf{Affect} &
  \textbf{\#Classes} \\
  \midrule

  Aff-Wild2~\cite{kollias2022abaw} &
  356 / 76 &
  340 / 71 &
  VA &
  8 \\

  IEMOCAP~\cite{busso2008iemocap} &
  8,214 / 1,818 &
  8 / 2 &
  VAD &
  10 \\

  CREMA-D~\cite{cao2014cremad} &
  5,974 / 1,463 &
  73 / 18 &
  $\times$ &
  6 \\

  AVCAffe~\cite{sarkar2023avcaffe} &
  770 / 180 &
  86 / 20 &
  VA &
  $\times$ \\

  Werewolf-XL~\cite{zhang2023werewolf} &
  11,638 / 2,868 &
  103 / 26 &
  VAD (PAD) &
  18 \\

  \bottomrule
  \end{tabular}%
  }
  \caption{\textbf{Dataset statistics.}
  \#Train/Test denotes the number of training and held-out prediction videos; \#Seen/Unseen denotes the number of training and held-out subjects; Affect indicates the affect dimensions; \#Classes denotes the number of categorical emotion classes. $\times$ indicates unavailable annotations.}
  \label{tab:dataset_statistics}
\end{table}

\begin{table*}[t]
  \centering
  \setlength{\tabcolsep}{3pt}
  \renewcommand{\arraystretch}{1.2}
  \scriptsize
  \resizebox{\textwidth}{!}{%
  \begin{tabular}{l|ccccc|cccccc|cccc|cc|cc}
  \toprule
  \textbf{Model}
  & \multicolumn{5}{c|}{\textbf{Aff-Wild2}}
  & \multicolumn{6}{c|}{\textbf{IEMOCAP}}
  & \multicolumn{4}{c|}{\textbf{CREMA-D}}
  & \multicolumn{2}{c|}{\textbf{AVCAffe}}
  & \multicolumn{2}{c}{\textbf{Werewolf-XL}} \\
  \cmidrule(lr){2-6}
  \cmidrule(lr){7-12}
  \cmidrule(lr){13-16}
  \cmidrule(lr){17-18}
  \cmidrule(lr){19-20}

  & \multicolumn{2}{c}{\textbf{VA}}
  & \multicolumn{3}{c|}{\textbf{EXPR7}}
  & \multicolumn{2}{c}{\textbf{VAD}}
  & \multicolumn{2}{c}{\textbf{EXPR10}}
  & \multicolumn{2}{c|}{\textbf{EXPR4}}
  & \multicolumn{2}{c}{\textbf{EXPR6}}
  & \multicolumn{2}{c|}{\textbf{EXPR4}}
  & \textbf{V} & \textbf{A}
  & \multicolumn{2}{c}{\textbf{PAD}} \\
  \cmidrule(lr){2-3}
  \cmidrule(lr){4-6}
  \cmidrule(lr){7-8}
  \cmidrule(lr){9-10}
  \cmidrule(lr){11-12}
  \cmidrule(lr){13-14}
  \cmidrule(lr){15-16}
  \cmidrule(lr){19-20}

  & CCC $\uparrow$ & PCC $\uparrow$
  & Macro-F1 $\uparrow$ & UAR $\uparrow$ & WAR $\uparrow$
  & CCC $\uparrow$ & PCC $\uparrow$
  & UAR $\uparrow$ & WAR $\uparrow$
  & UAR $\uparrow$ & WAR $\uparrow$
  & UAR $\uparrow$ & WAR $\uparrow$
  & UAR $\uparrow$ & WAR $\uparrow$
  & WA-F1 $\uparrow$ & WA-F1 $\uparrow$
  & CCC $\uparrow$ & PCC $\uparrow$ \\
  \midrule

  \multicolumn{20}{l}{\textbf{CLIP-based}} \\

  EmotionCLIP~\cite{zhang2023emotionclip}
  & 0.328 & 0.366
  & 0.245 & 0.262 & 0.629
  & 0.315 & 0.330
  & 0.176 & 0.288
  & 0.454 & 0.473
  & 0.508 & 0.521
  & 0.628 & 0.637
  & 0.336 & 0.270
  & 0.344 & 0.382 \\

  \rowcolor{sclaBlue}
  \quad \textbf{+ SCLA (ours)}
  & \textbf{0.439} & \textbf{0.473}
  & \textbf{0.322} & \textbf{0.335} & \textbf{0.659}
  & \textbf{0.355} & \textbf{0.384}
  & \textbf{0.187} & \textbf{0.310}
  & \textbf{0.474} & \textbf{0.483}
  & \textbf{0.641} & \textbf{0.648}
  & \textbf{0.749} & \textbf{0.755}
  & \textbf{0.366} & \textbf{0.321}
  & \textbf{0.391} & \textbf{0.429} \\

  \addlinespace

  CLIP-AU~\cite{zeeshan2026clipautt}
  & 0.401 & 0.430
  & 0.356 & 0.375 & 0.630
  & 0.393 & 0.419
  & 0.182 & 0.314
  & 0.459 & 0.498
  & 0.551 & 0.562
  & 0.669 & 0.677
  & 0.205 & 0.281
  & 0.364 & 0.389 \\

  \quad CLIP-AUTT
  & 0.356 & 0.369
  & 0.389 & 0.391 & 0.679
  & 0.378 & 0.407
  & 0.183 & 0.315
  & 0.459 & 0.498
  & 0.550 & 0.562
  & 0.668 & 0.675
  & 0.218 & 0.274
  & 0.362 & 0.386 \\

  \rowcolor{sclaBlue}
  \quad \textbf{+ SCLA (ours)}
  & \textbf{0.481} & \textbf{0.510}
  & \textbf{0.392} & \textbf{0.410} & \textbf{0.710}
  & \textbf{0.418} & \textbf{0.463}
  & \textbf{0.202} & \textbf{0.337}
  & \textbf{0.471} & \textbf{0.515}
  & \textbf{0.637} & \textbf{0.644}
  & \textbf{0.756} & \textbf{0.762}
  & \textbf{0.247} & \textbf{0.364}
  & \textbf{0.409} & \textbf{0.445} \\

  \midrule

  \multicolumn{20}{l}{\textbf{AffectNet-based}} \\

  EmotiEffNet~\cite{savchenko2024emotieffnet}
  & 0.447 & 0.520
  & 0.286 & 0.315 & 0.697
  & 0.403 & 0.454
  & 0.202 & 0.318
  & 0.500 & 0.513
  & 0.650 & 0.660
  & 0.750 & 0.759
  & 0.403 & 0.408
  & 0.278 & 0.303 \\

  \rowcolor{sclaBlue}
  \quad \textbf{+ SCLA (ours)}
  & \textbf{0.482} & \textbf{0.543}
  & \textbf{0.319} & \textbf{0.341} & 0.655
  & \textbf{0.414} & \textbf{0.471}
  & 0.201 & \textbf{0.326}
  & \textbf{0.505} & \textbf{0.529}
  & \textbf{0.710} & \textbf{0.718}
  & \textbf{0.790} & \textbf{0.797}
  & \textbf{0.412} & \textbf{0.415}
  & \textbf{0.363} & \textbf{0.392} \\

  \midrule

  \multicolumn{20}{l}{\textbf{MAE-based}} \\

  HiCMAE~\cite{sun2024hicmae}
  & 0.360 & 0.373
  & 0.234 & 0.255 & 0.592
  & 0.595 & 0.633
  & 0.322 & 0.520
  & 0.690 & 0.694
  & 0.824 & 0.829
  & 0.904 & 0.908
  & 0.362 & 0.311
  & 0.441 & 0.480 \\

  \rowcolor{sclaBlue}
  \quad \textbf{+ SCLA (ours)}
  & \textbf{0.443} & \textbf{0.463}
  & \textbf{0.347} & \textbf{0.339} & \textbf{0.652}
  & \textbf{0.596} & \textbf{0.635}
  & \textbf{0.324} & \textbf{0.521}
  & 0.688 & 0.693
  & \textbf{0.832} & \textbf{0.836}
  & \textbf{0.911} & \textbf{0.914}
  & 0.323 & \textbf{0.329}
  & \textbf{0.454} & \textbf{0.496} \\

  \addlinespace

  AVF-MAE++~\cite{wu2025avfmae}
  & 0.380 & 0.407
  & 0.245 & 0.270 & 0.587
  & 0.568 & 0.621
  & 0.218 & 0.357
  & 0.646 & 0.638
  & 0.823 & 0.827
  & 0.917 & 0.919
  & 0.192 & 0.383
  & 0.471 & 0.574 \\

  \rowcolor{sclaBlue}
  \quad \textbf{+ SCLA (ours)}
  & \textbf{0.473} & \textbf{0.493}
  & \textbf{0.342} & \textbf{0.349} & \textbf{0.639}
  & \textbf{0.570} & \textbf{0.624}
  & \textbf{0.237} & \textbf{0.412}
  & 0.626 & 0.625
  & \textbf{0.831} & \textbf{0.834}
  & \textbf{0.922} & \textbf{0.923}
  & \textbf{0.290} & 0.361
  & \textbf{0.482} & 0.569 \\

  \bottomrule
  \end{tabular}%
  }
  \vspace{-0.1in}
  \caption{\textbf{General prediction performance.}
  Our method is denoted by \textbf{+ SCLA (ours)}.
  Blue rows highlight our method.
  Bold scores indicate improvements over the corresponding
  population-level predictor. $\uparrow$ indicates
  that higher values are better.}
  \label{tab:general_scla}
\end{table*}

\begin{table*}[t]
  \centering
  \setlength{\tabcolsep}{3pt}
  \renewcommand{\arraystretch}{1.15}
  \scriptsize
  \resizebox{\textwidth}{!}{%
  \begin{tabular}{ll|cc|ccc|cc|cc|c}
  \toprule
  \textbf{Family}
  & \textbf{Model}
  & \multicolumn{2}{c|}{\textbf{Aff-Wild2}}
  & \multicolumn{3}{c|}{\textbf{IEMOCAP}}
  & \multicolumn{2}{c|}{\textbf{CREMA-D}}
  & \multicolumn{2}{c|}{\textbf{AVCAffe}}
  & \multicolumn{1}{c}{\textbf{Werewolf-XL}} \\
  \cmidrule(lr){3-4}
  \cmidrule(lr){5-7}
  \cmidrule(lr){8-9}
  \cmidrule(lr){10-11}
  \cmidrule(lr){12-12}

  & & \textbf{VA} & \textbf{EXPR7}
  & \textbf{VAD} & \textbf{EXPR10} & \textbf{EXPR4}
  & \textbf{EXPR6} & \textbf{EXPR4}
  & \textbf{V} & \textbf{A}
  & \textbf{PAD} \\

  & & B-PCC $\uparrow$ & B-JSD $\downarrow$
  & B-PCC $\uparrow$ & B-JSD $\downarrow$ & B-JSD $\downarrow$
  & B-JSD $\downarrow$ & B-JSD $\downarrow$
  & B-JSD $\downarrow$ & B-JSD $\downarrow$
  & B-PCC $\uparrow$ \\
  \midrule

  \multirow{5}{*}{\textbf{CLIP-based}}
  & EmotionCLIP
  & 0.381 & 0.285
  & 0.216 & 0.081 & 0.045
  & 0.151 & 0.108
  & 0.235 & 0.364
  & 0.444 \\

  & \cellcolor{sclaBlue}\textbf{+ SCLA (ours)}
  & \cellcolor{sclaBlue}\textbf{0.623}
  & \cellcolor{sclaBlue}\textbf{0.196}
  & \cellcolor{sclaBlue}\textbf{0.223}
  & \cellcolor{sclaBlue}\textbf{0.051}
  & \cellcolor{sclaBlue}\textbf{0.037}
  & \cellcolor{sclaBlue}\textbf{0.068}
  & \cellcolor{sclaBlue}\textbf{0.036}
  & \cellcolor{sclaBlue}\textbf{0.194}
  & \cellcolor{sclaBlue}\textbf{0.286}
  & \cellcolor{sclaBlue}\textbf{0.518} \\

  & CLIP-AU
  & 0.428 & 0.183
  & 0.501 & 0.086 & 0.071
  & 0.173 & 0.123
  & 0.424 & 0.350
  & 0.457 \\

  & CLIP-AUTT
  & 0.387 & 0.176
  & 0.372 & 0.080 & 0.067
  & 0.174 & 0.123
  & 0.472 & 0.500
  & 0.448 \\

  & \cellcolor{sclaBlue}\textbf{+ SCLA (ours)}
  & \cellcolor{sclaBlue}\textbf{0.633}
  & \cellcolor{sclaBlue}\textbf{0.149}
  & \cellcolor{sclaBlue}\textbf{0.562}
  & \cellcolor{sclaBlue}\textbf{0.040}
  & \cellcolor{sclaBlue}\textbf{0.050}
  & \cellcolor{sclaBlue}\textbf{0.075}
  & \cellcolor{sclaBlue}\textbf{0.040}
  & \cellcolor{sclaBlue}\textbf{0.293}
  & \cellcolor{sclaBlue}\textbf{0.259}
  & \cellcolor{sclaBlue}\textbf{0.568} \\

  \midrule

  \multirow{2}{*}{\textbf{AffectNet-based}}
  & EmotiEffNet
  & 0.597 & 0.357
  & 0.132 & 0.083 & 0.048
  & 0.106 & 0.075
  & 0.195 & 0.315
  & 0.298 \\

  & \cellcolor{sclaBlue}\textbf{+ SCLA (ours)}
  & \cellcolor{sclaBlue}\textbf{0.688}
  & \cellcolor{sclaBlue}\textbf{0.235}
  & \cellcolor{sclaBlue}\textbf{0.216}
  & \cellcolor{sclaBlue}\textbf{0.062}
  & \cellcolor{sclaBlue}\textbf{0.032}
  & \cellcolor{sclaBlue}\textbf{0.059}
  & \cellcolor{sclaBlue}\textbf{0.036}
  & \cellcolor{sclaBlue}\textbf{0.175}
  & \cellcolor{sclaBlue}\textbf{0.269}
  & \cellcolor{sclaBlue}\textbf{0.510} \\

  \midrule

  \multirow{4}{*}{\textbf{MAE-based}}
  & HiCMAE
  & 0.428 & 0.198
  & 0.428 & 0.021 & 0.010
  & 0.040 & 0.023
  & 0.208 & \textbf{0.494}
  & 0.554 \\

  & \cellcolor{sclaBlue}\textbf{+ SCLA (ours)}
  & \cellcolor{sclaBlue}\textbf{0.655}
  & \cellcolor{sclaBlue}\textbf{0.176}
  & \cellcolor{sclaBlue}\textbf{0.437}
  & \cellcolor{sclaBlue}\textbf{0.019}
  & \cellcolor{sclaBlue}\textbf{0.009}
  & \cellcolor{sclaBlue}\textbf{0.035}
  & \cellcolor{sclaBlue}\textbf{0.017}
  & \cellcolor{sclaBlue}\textbf{0.207}
  & \cellcolor{sclaBlue}0.496
  & \cellcolor{sclaBlue}\textbf{0.627} \\

  & AVF-MAE++
  & 0.375 & 0.214
  & 0.248 & 0.059 & 0.019
  & 0.040 & 0.017
  & 0.199 & 0.208
  & 0.675 \\

  & \cellcolor{sclaBlue}\textbf{+ SCLA (ours)}
  & \cellcolor{sclaBlue}\textbf{0.594}
  & \cellcolor{sclaBlue}\textbf{0.181}
  & \cellcolor{sclaBlue}\textbf{0.277}
  & \cellcolor{sclaBlue}\textbf{0.018}
  & \cellcolor{sclaBlue}\textbf{0.014}
  & \cellcolor{sclaBlue}\textbf{0.037}
  & \cellcolor{sclaBlue}\textbf{0.015}
  & \cellcolor{sclaBlue}\textbf{0.165}
  & \cellcolor{sclaBlue}\textbf{0.180}
  & \cellcolor{sclaBlue}\textbf{0.676} \\

  \bottomrule
  \end{tabular}%
  }

  \vspace{-0.1in}
  \caption{\textbf{Between-Subject Calibration.}
  Our method is denoted by \textbf{+ SCLA (ours)}.
  Blue highlighting indicates our method, excluding
  the model-family column.
  Continuous affect is evaluated using
  between-subject PCC (B-PCC, $\uparrow$),
  while categorical emotion and ordinal
  affect are evaluated using between-subject
  Jensen--Shannon divergence (B-JSD, $\downarrow$).
  Bold indicates improvements over the
  corresponding population predictor;
  complete within-person results are
  provided in the supplementary.}
  \label{tab:diagnostics_scla}
\end{table*}

%% file: sec/4_exp.tex
\section{Experiments}
\label{sec:experiments}

\subsection{Dataset Setting}
\label{sec:dataset_setting}
We evaluate on 5 datasets with diverse recording conditions and affect annotations. (1) \textbf{Aff-Wild2}~\cite{kollias2022abaw} contains in-the-wild facial videos annotated with continuous VA and 8 emotion categories. We exclude the \textit{Other} category. (2) \textbf{IEMOCAP}~\cite{busso2008iemocap} consists of dyadic interactions from 10 actors, annotated with valence, arousal, and dominance (VAD) and categorical emotions. (3) \textbf{CREMA-D}~\cite{cao2014cremad} contains 91 actors/actresses across 6 emotion categories. (4) \textbf{AVCAffe}~\cite{sarkar2023avcaffe} captures remote collaborative interactions from 106 participants, with ordinal VA ratings. (5) \textbf{Werewolf-XL}~\cite{zhang2023werewolf} contains spontaneous group interactions from 129 subjects, annotated with pleasure, arousal, and dominance (PAD) and 18 emotion categories. We use subject-disjoint evaluation splits where identity information is available, with dataset-specific prediction units and label configurations. Detailed dataset statistics are summarized in Tab.~\ref{tab:dataset_statistics}.

\subsection{Experiment Setting}
\paragraph{Population Emotion Predictors.}
\label{population_predictor}
We evaluate 5 SOTA population emotion predictors from 3 architectural families. (1) \textbf{CLIP-based methods} include EmotionCLIP~\cite{zhang2023emotionclip}, which aligns verbal and nonverbal emotion representations through contrastive learning, and CLIP-AUTT~\cite{zeeshan2026clipautt}, which leverages AU~\cite{ekman1978facs} prompts to capture fine-grained expressions. We evaluate both CLIP-AU, its population-level predictor, and CLIP-AUTT, which performs test-time personalization. We apply SCLA only to CLIP-AU to isolate the effect of our framework, while using CLIP-AUTT as an existing personalization baseline. (2) \textbf{AffectNet-based methods} include EmotiEffNet~\cite{savchenko2024emotieffnet}, an EfficientNet-based model pretrained on facial affect data. (3) \textbf{Masked autoencoder (MAE)-based methods} include HiCMAE~\cite{sun2024hicmae}, which combines hierarchical masked reconstruction and cross-modal contrastive learning, and AVF-MAE++~\cite{wu2025avfmae}, which learns audio-visual affect representations through scalable masked modeling and cross-modal correlation learning.

\vspace{-1.4em}
\paragraph{Implementation Details.}
\label{implementation}
We first adapt each population-level emotion predictor to the target dataset and freeze its parameters during personalization.  For query adaptation, we extract AU~\cite{ekman1978facs} features from query videos using OpenFace v2~\cite{baltrusaitis2018openface} and encode their temporal dynamics to obtain the query adaptation representations.  For each individual, we generate behavioral descriptions from unlabeled support clips using Qwen3-VL-8B-Instruct~\cite{bai2025qwen3vl} and encode them with frozen Qwen3-Embedding-0.6B~\cite{zhang2025qwen3embedding}, obtaining 1,024-dimensional embeddings. We reduce the aggregated support representation to 16 dimensions using PCA fitted on the training data. The support-conditioned adapter predicts an additive bias and a rank-2 correction matrix. We initialize the adapter from a separately trained AU-based personalization model and optimize it using AdamW with a learning rate of $10^{-4}$. All population-level predictors and feature encoders remain frozen during adapter training.

\vspace{-1.7em}
\paragraph{Inference.}
For each unseen individual, we independently sample five support sets, each containing $K=16$ unlabeled clips, to account for support-set variability. Support clips are selected to avoid overlap with the corresponding query segments. The aggregated support embedding conditions the low-rank adapter to generate person-specific corrections to the frozen population predictor's outputs. These corrections are shared across frames within each query block or applied to individual clips, depending on the dataset. We report results aggregated across the five support sets. All model parameters remain fixed during inference.

\subsection{Evaluation Metrics}
\label{sec:metrics}
We evaluate our framework in two complementary ways:

\vspace{-1.2em}
\paragraph{General Prediction Performance.}
\label{sec:general_performance}
For continuous affect, we report
Concordance Correlation Coefficient (CCC)~\cite{lin1989ccc}
and Pearson Correlation Coefficient (PCC).
For categorical emotion recognition, we report
macro-averaged F1 (Macro-F1), Unweighted Average
Recall (UAR), and Weighted Average Recall (WAR).
For AVCAffe~\cite{sarkar2023avcaffe}, we follow
prior works~\cite{sun2024hicmae,wu2025avfmae}
and report weighted F1 (WA-F1).

\vspace{-1.4em}
\paragraph{Between-Subject Analysis.} Following psychological research on between-subject affective variation~\cite{brose2015affect,curran2011disaggregation}, we focus on evaluating how well personalization captures differences across individuals. For continuous affect, we report between-subject PCC (B-PCC), measuring the correlation of individual mean affective levels. For categorical emotion, including ordinal affect, we report between-subject Jensen--Shannon divergence (B-JSD)~\cite{lin1991divergence}, measuring the alignment between predicted and ground-truth individual emotion distributions. Complementary within-subject metrics and detailed formulations are provided in the supplementary.

\subsection{Main Results}
We evaluate our model across 5 datasets and 5 population emotion predictors, with results summarized in Tabs.~\ref{tab:general_scla} and
\ref{tab:diagnostics_scla}. We denote continuous affect estimation by its dimensions (e.g., VA for valence--arousal and VAD for valence--arousal-dominance), and categorical emotion recognition by EXPR followed by the number of emotion classes (e.g., EXPR7). Werewolf-XL uses pleasure instead of valence (PAD), while AVCAffe evaluates valence (V) and arousal (A) as separate ordinal classification tasks.

\vspace{-1.5em}
\paragraph{General Prediction Performance.}
\label{sec:general_performance_results}
As shown in Tab.~\ref{tab:general_scla}, SCLA generally improves prediction performance across diverse datasets, affective tasks, and population predictors. For example, SCLA improves AVF-MAE++ from 0.380 to 0.473 in VA CCC and from 0.245 to 0.342 in EXPR7 Macro-F1 on Aff-Wild2, demonstrating its effectiveness for both continuous and categorical emotion prediction. The improvements also extend to other datasets; SCLA increases EmotionCLIP's UAR from 0.508 to 0.641 on CREMA-D EXPR6. These results show that subject-specific adaptation can enhance existing population predictors without modifying their parameters.

\vspace{-1.4em}
\paragraph{Between-Subject Analysis.}
\label{sec:b_w_results}
Tab.~\ref{tab:diagnostics_scla} examines whether the improvements reflect better modeling of individual differences in emotional behavior. SCLA consistently improves between-subject performance for continuous affect and categorical emotion, as reflected by higher B-PCC and lower B-JSD, respectively. Notably, SCLA also outperforms the existing personalization method CLIP-AUTT, achieving average relative improvements of 39.5\%, 42.1\%, 62.2\%, 43.1\%, and 26.8\% in between-subject performance on each dataset, respectively. These results demonstrate that SCLA improves subject-specific calibration across diverse datasets and population predictors. Additional within-subject evaluations are provided in the supplementary.

%% file: sec/5_ana.tex
\section{Analysis}
\label{sec:analysis}
We conduct ablation studies to investigate the effectiveness of SCLA's task-specific calibration mechanisms and the contribution of subject-specific behavioral information. Specifically, we examine (1) the subject affective anchor for continuous affect estimation, (2) the subject categorical residual for emotion recognition, and (3) the influence of personalization strength on prediction performance. To assess whether improvements arise from genuine subject-specific adaptation, we compare performance using correct-person (C) and wrong-person (W) support, drawn from the target and another individual, respectively. We denote the performance difference as C--W, measured using PCC for VA and Macro-F1 for EXPR7, and report it in percentage points. Larger positive C--W values indicate greater benefits from the correct individual's support.

We conduct experiments on Aff-Wild2~\cite{kollias2022abaw} VA and EXPR7 using $K=16$ unlabeled support observations and frozen population predictors from three model families: CLIP-AU~\cite{zeeshan2026clipautt}, EmotiEffNet~\cite{savchenko2024emotieffnet}, and AVF-MAE++~\cite{wu2025avfmae}.

\begin{table}[t]
  \centering
  \setlength{\tabcolsep}{4pt}
  \renewcommand{\arraystretch}{1.2}
  \scriptsize
  \begin{tabular}{ll|ccc}
  \toprule
  \textbf{Predictor}
  & \textbf{Ablation Method}
  & \textbf{PCC} $\uparrow$
  & \textbf{B-PCC} $\uparrow$
  & \textbf{C--W} $\uparrow$ \\
  \midrule

  \multirow{4}{*}{\textbf{CLIP-AU~\cite{zeeshan2026clipautt}}}
  & PEP
  & 43.12 & 42.79 & 0.00 \\
  & PEP-anchor
  & 45.50 & 50.61 & \textbf{4.09} \\
  & Query-adaptation-only
  & 46.08 & 49.74 & 0.00 \\
  & \cellcolor{sclaBlue}\textbf{SCLA (ours)}
  & \cellcolor{sclaBlue}\textbf{49.70}
  & \cellcolor{sclaBlue}\textbf{58.23}
  & \cellcolor{sclaBlue}3.62 \\

  \midrule

  \multirow{4}{*}{\textbf{EmotiEffNet~\cite{savchenko2024emotieffnet}}}
  & PEP
  & 52.09 & 59.65 & 0.00 \\
  & PEP-anchor
  & 52.53 & 64.73 & \textbf{3.82} \\
  & Query-adaptation-only
  & 52.57 & 60.59 & 0.00 \\
  & \cellcolor{sclaBlue}\textbf{SCLA (ours)}
  & \cellcolor{sclaBlue}\textbf{54.32}
  & \cellcolor{sclaBlue}\textbf{65.64}
  & \cellcolor{sclaBlue}2.50 \\

  \midrule

  \multirow{4}{*}{\textbf{AVF-MAE++~\cite{wu2025avfmae}}}
  & PEP
  & 40.79 & 37.50 & 0.00 \\
  & PEP-anchor
  & 41.95 & 41.47 & 2.54 \\
  & Query-adaptation-only
  & 43.32 & 43.40 & 0.00 \\
  & \cellcolor{sclaBlue}\textbf{SCLA (ours)}
  & \cellcolor{sclaBlue}\textbf{45.42}
  & \cellcolor{sclaBlue}\textbf{48.17}
  & \cellcolor{sclaBlue}\textbf{5.87} \\

  \bottomrule
  \end{tabular}
  \vspace{-0.1in}
  \caption{\textbf{Effect of Subject Affective Anchor}
  on Aff-Wild2 VA~\cite{kollias2022abaw}.
  Blue rows highlight SCLA (ours).
  B-PCC denotes between-subject Pearson correlation.
  C--W denotes the PCC difference between
  correct- and wrong-subject support,
  in percentage points.
  Best result in \textbf{bold} for each
  predictor and metric.}
  \label{tab:anchor_ablation}
\end{table}

\vspace{-1.5em}
\paragraph{Effect of Subject Affective Anchor.}
\label{sec:affect_anch}
We examine the role of the affective reference in
continuous affect personalization. We compare four variants: (1) \textbf{PEP}, the frozen population predictor without personalization; (2) \textbf{PEP-anchor}, which applies the support-conditioned correction to the population affective anchor instead of subject anchor; (3) \textbf{Query-adaptation-only}, which replaces the population affective anchor with the query adaptation reference without subject-specific correction; and (4) \textbf{Subject affective anchor (ours)}, which combines the query adaptation reference with the support-conditioned correction to obtain a subject-specific affective anchor.

\begin{table}[t]
  \centering
  \setlength{\tabcolsep}{4pt}
  \renewcommand{\arraystretch}{1.2}
  \scriptsize
  \begin{tabular}{ll|ccc}
  \toprule
  \textbf{Predictor}
  & \textbf{Ablation Method}
  & \textbf{Macro-F1} $\uparrow$
  & \textbf{B-JSD} $\downarrow$
  & \textbf{C--W} $\uparrow$ \\
  \midrule

  \multirow{4}{*}{\textbf{CLIP-AU~\cite{zeeshan2026clipautt}}}
  & PEP
  & 0.356 & 0.127 & 0.00 \\
  & Query-only
  & 0.332 & 0.128 & 0.00 \\
  & Subject bias
  & 0.377 & 0.124 & 7.82 \\
  & \cellcolor{sclaBlue}\textbf{SCLA (ours)}
  & \cellcolor{sclaBlue}\textbf{0.392}
  & \cellcolor{sclaBlue}\textbf{0.123}
  & \cellcolor{sclaBlue}\textbf{10.42} \\

  \midrule

  \multirow{4}{*}{\textbf{EmotiEffNet~\cite{savchenko2024emotieffnet}}}
  & PEP
  & 0.286 & 0.248 & 0.00 \\
  & Query-only
  & 0.266 & 0.172 & 0.00 \\
  & Subject bias
  & \textbf{0.323} & 0.164 & 8.95 \\
  & \cellcolor{sclaBlue}\textbf{SCLA (ours)}
  & \cellcolor{sclaBlue}0.319
  & \cellcolor{sclaBlue}\textbf{0.163}
  & \cellcolor{sclaBlue}\textbf{9.14} \\

  \midrule

  \multirow{4}{*}{\textbf{AVF-MAE++~\cite{wu2025avfmae}}}
  & PEP
  & 0.245 & 0.149 & 0.00 \\
  & Query-only
  & 0.289 & 0.133 & 0.00 \\
  & Subject bias
  & 0.333 & 0.128 & 7.76 \\
  & \cellcolor{sclaBlue}\textbf{SCLA (ours)}
  & \cellcolor{sclaBlue}\textbf{0.342}
  & \cellcolor{sclaBlue}\textbf{0.125}
  & \cellcolor{sclaBlue}\textbf{8.91} \\

  \bottomrule
  \end{tabular}
  \vspace{-0.05in}
  \caption{\textbf{Effect of Subject Categorical Residual}
  on Aff-Wild2 EXPR7~\cite{kollias2022abaw}.
  Blue rows highlight SCLA (ours).
  B-JSD denotes between-subject
  Jensen--Shannon divergence.
  C--W is the Macro-F1 difference between
  correct- and wrong-subject support,
  in \% points.
  Best result in \textbf{bold} for each predictor and metric.}
  \label{tab:categorical_ablation}
\end{table}

As shown in Tab.~\ref{tab:anchor_ablation}, our method achieves the highest overall and between-subject PCC across all three predictors, demonstrating the effectiveness of combining the query adaptation reference with subject-specific correction. Although PEP-anchor achieves slightly higher C--W for some predictors, our method provides stronger overall affective calibration while maintaining between-subject metrics.

\vspace{-1.2em}
\paragraph{Effect of Subject Categorical Residual.}
We investigate the contributions of subject-specific behavioral information and query adaptation to categorical personalization. We compare four variants: (1) \textbf{PEP}, the frozen population
predictor only; (2) \textbf{Subject bias}, which applies class-specific corrections using the subject's behavioral profile without query adaptation; (3) \textbf{Query-only}, which applies corrections using query adaptation without the subject's behavioral profile; and (4) \textbf{Ours}, which combines both sources through the subject categorical
residual.

As shown in Tab.~\ref{tab:categorical_ablation},
our method achieves the highest Macro-F1 for
CLIP-AU and AVF-MAE++, while remaining competitive with Subject bias on EmotiEffNet. Compared with PEP and Query-only, the improvements
highlight the importance of subject-specific behavioral information, while the gains over Subject bias demonstrate the additional benefit of query-dependent interactions. Most importantly, our method achieves the lowest
B-JSD and highest C--W across all three predictors, indicating improved between-subject distributional alignment and greater sensitivity to the correct subject's support observations.

\begin{figure}[t]
    \centering
    \begin{subfigure}{\columnwidth}
        \centering
        \includegraphics[width=\linewidth]{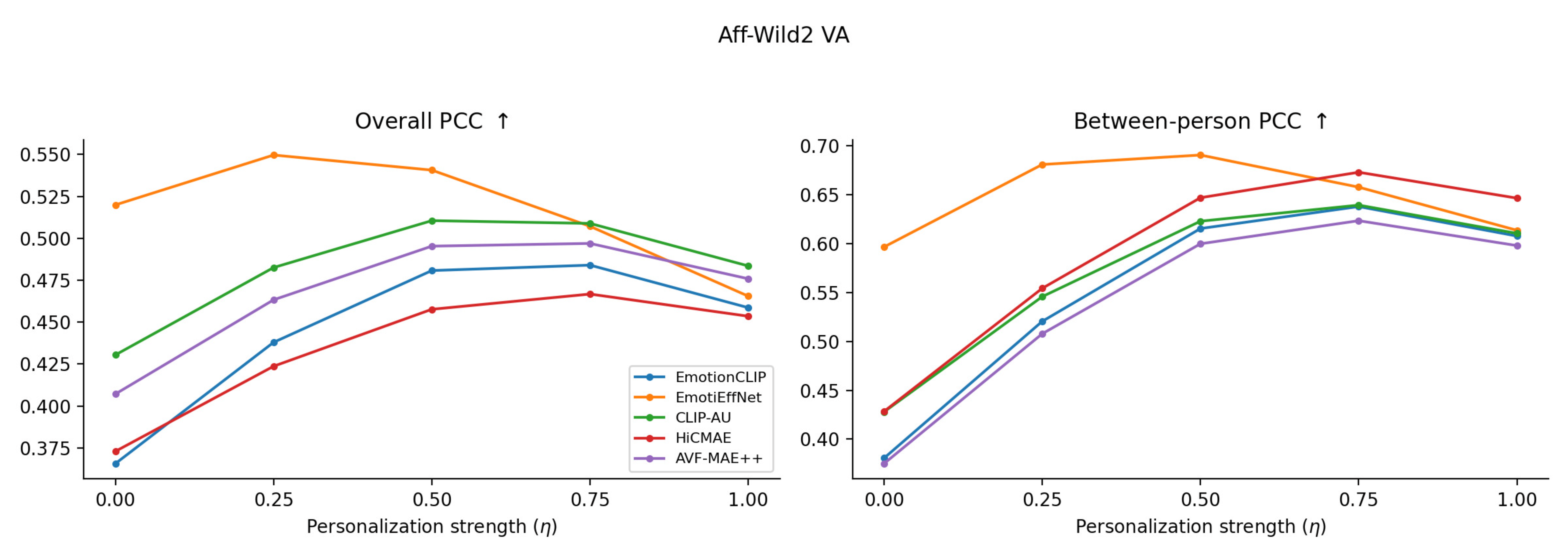}
        \caption{Continuous affect estimation.}
        \label{fig:strength_va}
    \end{subfigure}

    \vspace{-0.3em}

    \begin{subfigure}{\columnwidth}
        \centering
        \includegraphics[width=\linewidth]{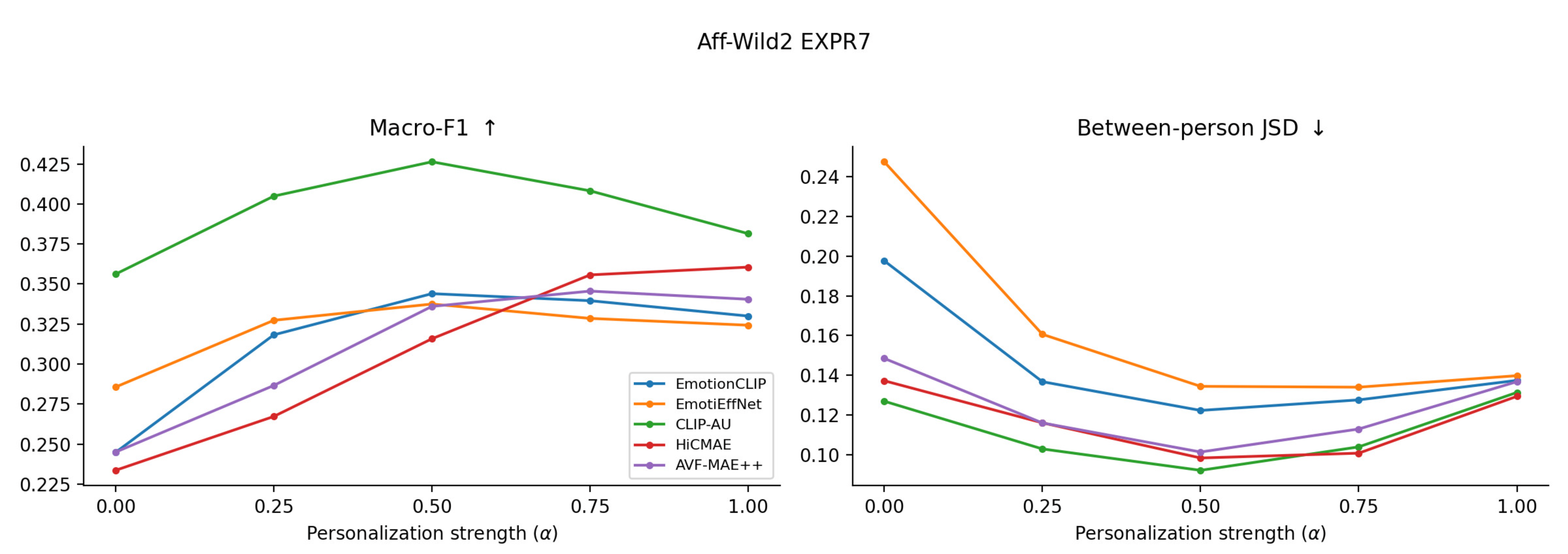}
        \caption{Categorical emotion recognition.}
        \label{fig:strength_expr}
    \end{subfigure}

    \vspace{-0.1in}
    \caption{\textbf{Effect of Personalization Strength} on Aff-Wild2~\cite{kollias2022abaw}. (a) Overall and between-person PCC as the VA calibration strength $\eta$ varies. (b) Macro-F1 and between-person JSD as the EXPR calibration strength $\alpha$ varies. Moderate personalization generally improves prediction performance and between-person alignment, while stronger corrections may reduce accuracy. Each curve shows the mean across 3 seeds.}
    \label{fig:strength_ablation}
\end{figure}

\vspace{-1.2em}
\paragraph{Effect of Personalization Strength.}
We examine the influence of personalization strength by varying $\eta$ and $\alpha$ in Eq.~\ref{eq:va_personalization} and Eq.~\ref{eq:expr_personalization}, respectively, while keeping the trained checkpoints fixed. As shown in Fig.~\ref{fig:strength_ablation}, moderate personalization generally yields the best prediction performance across predictors. For VA, overall PCC typically peaks at intermediate strengths, while between-subject PCC increases substantially over the population baseline before slightly declining at higher strengths. For EXPR, Macro-F1 generally improves with increasing personalization strength before saturating or declining, while between-subject JSD reaches its minimum around $\alpha=0.5$ for most predictors. These results demonstrate that subject-conditioned calibration improves both prediction performance and between-subject alignment, while highlighting the importance of balancing population predictions with subjec-specific corrections to avoid over-calibration.

%% file: sec/6_con.tex
\section{Conclusion and Discussion}
\label{sec:conclusion}
We introduced SCLA, a support-conditioned framework that personalizes population emotion predictors to unseen individuals using a small set of unlabeled observations. Through subject-specific low-rank corrections, SCLA improves both continuous affect estimation and categorical emotion recognition. Experiments across 5 datasets and 5 population predictors demonstrate consistent improvements in prediction and between-subject alignment.

Our findings highlight the importance of accounting for individual differences in emotion understanding, particularly in clinical settings where emotional distress may manifest through subtle, personalized facial behaviors. Future work will investigate SCLA on clinical interview videos to better distinguish characteristic expressions from meaningful emotional changes and support individualized affective assessment.

\section{LLM Usage Statement}
We used Claude (Anthropic) as a writing and coding assistant and ChatGPT (OpenAI) as a writing assistant. For the paper, they drafted parts of the text that the authors revised, edited the text for grammar, clarity and length, and helped with figure layouts. For the research, they helped write and debug the training, evaluation and analysis scripts.

%% file: sec/X_suppl.tex
\setcounter{page}{1}
\setcounter{section}{0} 
\maketitlesupplementary

\section{Overview}
\label{sec:overview}
This supplementary material is organized as follows:
\begin{itemize}
    \item Sec.~\ref{sec:imple_detail} provides additional implementation details, including dataset preparation (Sec.~\ref{subsec:data_prep}), population emotion predictors (Sec.~\ref{subsec:pep}), query adaptation encoder (Sec.~\ref{subsec:query_adaptation}), prompt design (Sec.~\ref{subsec:prompt_design}), personalization metrics (Sec.~\ref{subsec:personalization_metrics}), and computational efficiency (Sec.~\ref{subsec:efficiency}).

    \item Sec.~\ref{sec:additional_results} presents additional evaluations of within-subject performance (Sec.~\ref{subsec:within_subject_analysis}), comparisons with VLM baselines (Sec.~\ref{subsec:vlm_comparison}), and the consistency and distinctiveness of subject-specific adaptation parameters (Sec.~\ref{subsec:subject_repre_ana}).

    \item Sec.~\ref{sec:ablation} investigates the effects of behavioral profile dimensionality and description prompts (Sec.~\ref{subsec:behavioral_profile_representations}), adapter components and rank (Sec.~\ref{subsec:low_rank_adapter_design}), and support set size (Sec.~\ref{subsec:support_size}).
\end{itemize}

\section{Implementation Details}
\label{sec:imple_detail}

\begin{table*}[t]
\centering
\small
\setlength{\tabcolsep}{8pt}
\renewcommand{\arraystretch}{1.35}
\begin{tabular}{
    p{0.14\textwidth}
    p{0.22\textwidth}
    p{0.5\textwidth}
}
\toprule
\textbf{Dataset}
& \textbf{Continuous Affect}
& \textbf{Categorical Emotion} \\
\midrule

Aff-Wild2~\cite{kollias2022abaw}
& Valence, Arousal
& \textbf{EXPR7:} Neutral, Anger, Disgust, Fear,
  Happiness, Sadness, Surprise \\

\midrule

IEMOCAP~\cite{busso2008iemocap}
& Valence, Arousal, Dominance
& \textbf{EXPR10:} Neutral, Happiness, Sadness,
  Anger, Surprise, Fear, Disgust, Frustration,
  Excitement, Other
  \newline
  \textbf{EXPR4:} Anger, Happiness, Neutral, Sadness \\

\midrule

CREMA-D~\cite{cao2014cremad}
& --
& \textbf{EXPR6:} Anger, Disgust, Fear, Happy,
  Neutral, Sad
  \newline
  \textbf{EXPR4:} Anger, Happy, Neutral, Sad \\

\midrule

AVCAffe~\cite{sarkar2023avcaffe}
& Valence, Arousal \newline (five ordinal levels each)
& -- \\

\midrule

Werewolf-XL~\cite{zhang2023werewolf}
& Pleasure, Arousal, Dominance
& -- \\

\bottomrule
\end{tabular}
\vspace{-0.08in}
\caption{\textbf{Annotations across datasets.} Continuous affect dimensions and categorical emotion classes used in our experiments. For IEMOCAP EXPR4, Excitement is merged into Happiness. Aff-Wild2 excludes the \textit{Other} category. -- denotes a task not evaluated.}
\label{tab:dataset_labels}
\end{table*}

\subsection{Dataset Setting}
\label{subsec:data_prep}
We provide additional details on data preprocessing, evaluation splits, and support/query construction for the five datasets, with their emotion labels summarized in Tab.~\ref{tab:dataset_labels}. Unless otherwise specified, personalization uses $K=16$ unlabeled support observations with five independently sampled support sets per evaluation episode. PEP and SCLA are evaluated on the same eligible query observations to ensure fair comparisons.

\vspace{-1.5em}
\paragraph{Aff-Wild2~\cite{kollias2022abaw}.} Each subject-video is divided into short clips and chronological query blocks, with predictions and facial-behavior features aligned to the original frame indices. For categorical emotion (EXPR7), frames annotated as \textit{Other} are excluded from supervision and evaluation but retained for temporal context. Support observations are selected from the same subject-video while excluding the query block and overlapping clips. Experiments use three split/training seeds.

\vspace{-1.4em}
\paragraph{IEMOCAP~\cite{busso2008iemocap}.} We normalize the original VAD ratings from $[1,5]$ to $[-1,1]$ and merge Excitement into Happiness for EXPR4, following previous works~\cite{sun2024hicmae,wu2025avfmae}. We follow five leave-one-session-out folds, each holding out two unseen speakers for evaluation. Support observations are selected from the same speaker, excluding overlapping utterances and the corresponding query blocks.

\vspace{-1.5em}
\paragraph{CREMA-D~\cite{cao2014cremad}.} We divide the 91 actors into five actor-independent folds. For each fold, one group of actors is held out for testing, while the remaining groups are used for training and validation. Each clip is divided into four-second temporal blocks, with 16 sampled frames per block. Approximately one quarter of each actor's clips are reserved as queries, and support observations are sampled from the remaining clips.

\vspace{-1.5em}
\paragraph{AVCAffe~\cite{sarkar2023avcaffe}.} Each annotation belongs to a participant--task recording, with shorter segments inheriting the same label. We follow the official participant split of 86 training and 20 held-out subjects. Support and query observations are separated using fixed early/late segment reserves, allowing support from different tasks of the same participant. Evaluation is performed on eligible query segments and aggregated at the participant--task level.

\vspace{-1.5em}
\paragraph{Werewolf-XL~\cite{zhang2023werewolf}.} We evaluate individual speaking clips, normalizing the original PAD ratings from $[-2,2]$ to $[-1,1]$. We divide participants into five groups, ensuring that each participant belongs to only one group, and hold out one group for testing in each fold. Using the official participation records, we identify participants appearing in multiple sessions and divide their speaking clips within each session into up to eight chronological query blocks. Support excludes the query block, adjacent observations, and temporally overlapping clips, while allowing observations from other sessions involving the same participant.

\subsection{Population Emotion Predictor}
\label{subsec:pep}
We evaluate SCLA using five population emotion predictors (PEPs) initialized from released pretrained models and adapted to each target dataset using task-specific prediction heads. The resulting checkpoints remain frozen during SCLA training and evaluation.

\vspace{-1.6em}
\paragraph{EmotionCLIP~\cite{zhang2023emotionclip}.}
We use the pretrained video encoder to extract features from eight uniformly sampled frames per clip. The backbone remains frozen, and only task-specific prediction heads are trained. For continuous affect estimation, we use ridge regression, while categorical emotion recognition uses multinomial logistic regression. AVCAffe~\cite{sarkar2023avcaffe} uses separate five-class classifiers for VA. For longer recordings, features are extracted from temporal blocks and aggregated according to the dataset's prediction units. Feature normalization and regularization are determined using training-side data.

\begin{table}[t]
\centering
\small
\setlength{\tabcolsep}{8pt}
\begin{tabular}{ll}
\toprule
\textbf{AU} & \textbf{Facial Action} \\
\midrule
AU01 & Inner brow raiser \\
AU02 & Outer brow raiser \\
AU04 & Brow lowerer \\
AU05 & Upper lid raiser \\
AU06 & Cheek raiser \\
AU09 & Nose wrinkler \\
AU12 & Lip corner puller \\
AU15 & Lip corner depressor \\
AU17 & Chin raiser \\
AU20 & Lip stretcher \\
AU25 & Lips part \\
AU26 & Jaw drop \\
\bottomrule
\end{tabular}
\vspace{-0.08in}
\caption{The 12 OpenFace v2 AU intensity
channels used by the query adaptation encoder.}
\label{tab:au_features}
\end{table}

\vspace{-1.6em}
\paragraph{EmotiEffNet~\cite{savchenko2024emotieffnet}.}
We use an AffectNet~\cite{mollahosseini2019affectnet}-pretrained EfficientNet-B2~\cite{tan2019efficientnet} as a frozen facial feature extractor. For Aff-Wild2~\cite{kollias2022abaw}, VA uses a clip-constant regression probe, while EXPR7 uses a linear classification probe. For IEMOCAP~\cite{busso2008iemocap}, CREMA-D~\cite{cao2014cremad}, Werewolf-XL~\cite{zhang2023werewolf}, and AVCAffe~\cite{sarkar2023avcaffe}, we process the extracted features using an MLP with hidden dimensions of 256 and 64. Task-specific output layers predict continuous affect or categorical emotion, with separate five-class valence and arousal classifiers for AVCAffe. Each task-specific head is trained independently while the EfficientNet backbone remains frozen.

\vspace{-1.5em}
\paragraph{CLIP-AUTT~\cite{zeeshan2026clipautt}.}
We adopt the CLIP-AU architecture from CLIP-AUTT, using frozen CLIP ViT-B/32~\cite{radford2021learning} image and text encoders together with trainable AU-text adaptation, temporal modeling, and task-specific prediction heads. The temporal module processes ordered video-frame representations using four layers with 512-dimensional features. We train classification heads for the corresponding expression categories and extend the architecture with regression heads for continuous affect estimation. For AVCAffe~\cite{sarkar2023avcaffe}, separate five-class classifiers predict VA.

\vspace{-1.5em}
\paragraph{HiCMAE~\cite{sun2024hicmae}.} We initialize HiCMAE from its VoxCeleb2~\cite{chung2018voxceleb2} audiovisual pretrained checkpoint. Following its own training methodology, we fine-tune the pretrained audiovisual model on each target dataset with task-specific classification or regression heads. Audio and video inputs are temporally aligned, and predictions from multiple temporal windows are aggregated when applicable.

\vspace{-1.5em}
\paragraph{AVF-MAE++~\cite{wu2025avfmae}.} We initialize AVF-MAE++ from its pretrained audiovisual checkpoint. Similar to HiCMAE~\cite{sun2024hicmae}, we fine-tune the pretrained audiovisual model with task-specific classification or regression heads for each dataset. For IEMOCAP~\cite{busso2008iemocap}, we process 16-frame video windows with aligned 16-kHz audio and average predictions across two temporal views. CREMA-D~\cite{cao2014cremad} predictions are aggregated over contiguous clip segments, while AVCAffe~\cite{sarkar2023avcaffe} uses separate five-class valence and arousal classifiers. Werewolf-XL~\cite{zhang2023werewolf} uses a three-dimensional PAD regression head.

\subsection{Query Adaptation Encoder}
\label{subsec:query_adaptation}

\vspace{-0.4em}
\paragraph{AU Extraction and Normalization.} We extract facial Action Unit (AU)~\cite{ekman1978facs} intensities using OpenFace v2~\cite{baltrusaitis2018openface}. We select 12 AU intensity channels, summarized in Tab.~\ref{tab:au_features}. Each channel is standardized using the mean and standard deviation computed from the corresponding training data. Missing AU values are interpolated temporally where applicable, while frames without valid annotations or features remain excluded from evaluation.

\vspace{-1.5em}
\paragraph{Facial-behavior Adaptation Encoder.} As introduced in Sec.~\ref{subsubsec:query_adapt} of the main paper, the Facial-behavior Adaptation Encoder $g_A$ processes standardized AU sequences using a two-layer temporal Transformer with four attention heads, a hidden dimension of 128, and a feed-forward dimension of 256. The encoder uses a linear input projection and positional encoding. Depending on the task, we extract either 64-dimensional hidden features from an intermediate prediction head for continuous affect estimation or 128-dimensional Transformer features for categorical and ordinal prediction. Sequence sampling varies by dataset: IEMOCAP~\cite{busso2008iemocap}, AVCAffe~\cite{sarkar2023avcaffe}, and Werewolf-XL~\cite{zhang2023werewolf} use 32 sampled frames per observation, CREMA-D~\cite{cao2014cremad} uses 16 sampled frames per temporal block, and Aff-Wild2~\cite{kollias2022abaw} retains its aligned frame sequences. Temporal features are averaged within each observation or query block to construct the adaptation representation.

\begin{table}[t]
\centering
\scriptsize
\setlength{\tabcolsep}{3pt}
\renewcommand{\arraystretch}{1.6}
\begin{tabular}{@{}p{0.16\columnwidth}p{0.79\columnwidth}@{}}
\toprule
\textbf{Metric} & \textbf{Definition} \\
\midrule

\textbf{B-PCC}
&
$\displaystyle
\operatorname{corr}_s
\left(
\{\mu_s^{GT}\}_{s=1}^{S},
\{\hat{\mu}_s^P\}_{s=1}^{S}
\right)
$
\\[1em]

\midrule

\textbf{W-PCC}
&
$\displaystyle
\operatorname{corr}_{s,t}
\left(
y_{s,t}-\mu_s^{GT},
\hat y_{s,t}^P-\hat{\mu}_s^P
\right)
$
\\[1em]

\midrule

\textbf{B-JSD}
&
$\displaystyle
\frac{1}{S}\sum_s
\left[
H\!\left(\frac{\bar{\mathbf p}_s^P+
\boldsymbol{\pi}_s}{2}\right)
-\frac{H(\bar{\mathbf p}_s^P)+
H(\boldsymbol{\pi}_s)}{2}
\right],
$
\\[0.5em]
&
$\displaystyle
H(\mathbf p)=-\sum_{c=1}^{C}p_c\log p_c
$
\\[1em]

\midrule

\textbf{W-JSD}
&
\scalebox{0.78}{$\displaystyle
\frac{1}{S}\sum_s\frac{1}{N_s}\sum_t
\left[
H\!\left(\frac{\mathbf p_{s,t}^P+
\mathbf e_{y_{s,t}}}{2}\right)
-\frac{H(\mathbf p_{s,t}^P)+
H(\mathbf e_{y_{s,t}})}{2}
\right],
$}
\\[0.5em]
&
$\displaystyle
H(\mathbf p)=-\sum_{c=1}^{C}p_c\log p_c
$
\\[1em]
\bottomrule
\end{tabular}
\vspace{-0.08in}
\caption{\textbf{Formulas of personalization metrics.} $s$ indexes subjects, $t$ indexes their query observations, $S$ is the number of subjects, and $N_s$ is the number of queries for subject $s$. For continuous affect, $y_{s,t}$ and $\hat y_{s,t}^P$ denote ground-truth and personalized predictions. $\mu_s^{GT}$ and $\hat{\mu}_s^P$ are their subject-level means. For categorical emotion, $\mathbf p_{s,t}^P$ denotes predicted class probabilities, $\boldsymbol{\pi}_s$ is the empirical subject emotion distribution, and $\bar{\mathbf p}_s^P$ is its predicted counterpart. $C$ is the number of classes. $\operatorname{corr}_s$ computes Pearson correlation across subjects, whereas $\operatorname{corr}_{s,t}$ computes Pearson correlation across pooled subject-centered observations. PCC is computed separately for each affect dimension and then averaged.}
\label{tab:personalization_metrics}
\end{table}

\begin{table*}[t]
  \centering
  \setlength{\tabcolsep}{3pt}
  \renewcommand{\arraystretch}{1.15}
  \scriptsize
  \resizebox{\textwidth}{!}{%
  \begin{tabular}{ll|cc|ccc|cc|cc|c}
  \toprule
  \textbf{Family}
  & \textbf{Model}
  & \multicolumn{2}{c|}{\textbf{Aff-Wild2}}
  & \multicolumn{3}{c|}{\textbf{IEMOCAP}}
  & \multicolumn{2}{c|}{\textbf{CREMA-D}}
  & \multicolumn{2}{c|}{\textbf{AVCAffe}}
  & \multicolumn{1}{c}{\textbf{Werewolf-XL}} \\
  \cmidrule(lr){3-4}
  \cmidrule(lr){5-7}
  \cmidrule(lr){8-9}
  \cmidrule(lr){10-11}
  \cmidrule(lr){12-12}

  & & \textbf{VA} & \textbf{EXPR7}
  & \textbf{VAD} & \textbf{EXPR10} & \textbf{EXPR4}
  & \textbf{EXPR6} & \textbf{EXPR4}
  & \textbf{V} & \textbf{A}
  & \textbf{PAD} \\

  & & W-PCC $\uparrow$ & W-JSD $\downarrow$
  & W-PCC $\uparrow$ & W-JSD $\downarrow$ & W-JSD $\downarrow$
  & W-JSD $\downarrow$ & W-JSD $\downarrow$
  & W-JSD $\downarrow$ & W-JSD $\downarrow$
  & W-PCC $\uparrow$ \\
  \midrule

  \textbf{CLIP-based}
  & EmotionCLIP
  & 0.300 & 0.438
  & 0.380 & 0.597 & 0.446
  & 0.417 & 0.319
  & 0.524 & 0.577
  & 0.395 \\

  \rowcolor{sclaBlue}
  & \textbf{+ SCLA (ours)}
  & 0.287 & \textbf{0.343}
  & \textbf{0.399} & \textbf{0.587} & \textbf{0.444}
  & \textbf{0.320} & \textbf{0.226}
  & \textbf{0.486} & \textbf{0.519}
  & \textbf{0.416} \\

  & CLIP-AU
  & 0.358 & 0.281
  & 0.450 & 0.583 & 0.446
  & 0.400 & 0.288
  & 0.674 & 0.552
  & 0.385 \\

  & CLIP-AUTT
  & 0.441 & 0.258
  & 0.437 & 0.583 & 0.435
  & 0.400 & 0.288
  & 0.703 & 0.674
  & 0.387 \\

  \rowcolor{sclaBlue}
  & \textbf{+ SCLA (ours)}
  & 0.337 & 0.302
  & \textbf{0.461} & \textbf{0.565} & \textbf{0.434}
  & \textbf{0.311} & \textbf{0.202}
  & \textbf{0.570} & \textbf{0.489}
  & \textbf{0.425} \\

  \midrule

  \textbf{AffectNet-based}
  & EmotiEffNet
  & 0.381 & 0.534
  & 0.483 & 0.593 & 0.426
  & 0.304 & 0.217
  & 0.488 & 0.533
  & 0.292 \\

  \rowcolor{sclaBlue}
  & \textbf{+ SCLA (ours)}
  & 0.373 & \textbf{0.396}
  & \textbf{0.485} & \textbf{0.581} & \textbf{0.417}
  & \textbf{0.266} & \textbf{0.183}
  & \textbf{0.468} & \textbf{0.501}
  & \textbf{0.370} \\

  \midrule

  \textbf{MAE-based}
  & HiCMAE
  & 0.293 & 0.321
  & 0.650 & 0.332 & 0.227
  & 0.154 & 0.086
  & 0.312 & 0.513
  & 0.467 \\

  \rowcolor{sclaBlue}
  & \textbf{+ SCLA (ours)}
  & 0.284 & \textbf{0.315}
  & \textbf{0.651} & \textbf{0.331} & \textbf{0.226}
  & \textbf{0.150} & \textbf{0.079}
  & \textbf{0.268} & \textbf{0.497}
  & \textbf{0.470} \\

  & AVF-MAE++
  & 0.355 & 0.340
  & 0.656 & 0.382 & 0.280
  & 0.153 & 0.077
  & 0.394 & 0.340
  & 0.546 \\

  \rowcolor{sclaBlue}
  & \textbf{+ SCLA (ours)}
  & 0.342 & \textbf{0.319}
  & 0.655 & \textbf{0.361} & \textbf{0.264}
  & \textbf{0.150} & \textbf{0.076}
  & \textbf{0.370} & 0.335
  & \textbf{0.552} \\

  \bottomrule
  \end{tabular}%
  }

  \vspace{-0.08in}
  \caption{\textbf{Within-Subject Performance.} Our method is denoted by \textbf{+ SCLA (ours)}. Blue rows highlight our method. Continuous affect is evaluated using within-subject Pearson correlation (W-PCC, $\uparrow$), while categorical emotion and ordinal affect are evaluated using within-subject Jensen--Shannon divergence (W-JSD, $\downarrow$). Bold indicates improvements over the corresponding population predictor. CLIP-AUTT is included as a separate test-time personalization baseline.}
  \label{tab:within_diagnostics_scla}
\end{table*}

\begin{table}[t]
\centering
\small
\setlength{\tabcolsep}{4pt}
\renewcommand{\arraystretch}{1.15}
\resizebox{\columnwidth}{!}{%
\begin{tabular}{l|ccc|cccc}
\toprule
& \multicolumn{3}{c|}{\textbf{VA}}
& \multicolumn{4}{c}{\textbf{EXPR7}} \\
\cmidrule(lr){2-4}
\cmidrule(lr){5-8}
\textbf{Method}
& CCC $\uparrow$
& PCC $\uparrow$
& B-PCC $\uparrow$
& Macro-F1 $\uparrow$
& UAR $\uparrow$
& WAR $\uparrow$
& B-JSD $\downarrow$ \\
\midrule

Qwen3-VL~\cite{bai2025qwen3vl}
& 0.3520 & 0.3856 & 0.6179
& 0.1849 & 0.2445 & 0.3076 & 0.2277 \\

\quad + PEP
& 0.4388 & 0.4633 & 0.5330
& 0.2717 & 0.3067 & 0.5390 & 0.1866 \\

\midrule

Emotion-LLaMA-v2~\cite{peng2026emotionllamav2}
& 0.2839 & 0.3482 & \textbf{0.6406}
& 0.1787 & 0.2538 & 0.3230 & 0.3476 \\

\quad + PEP
& 0.4226 & 0.4765 & 0.5880
& 0.2887 & 0.3269 & 0.5875 & 0.2002 \\

\midrule

VideoLLaMA3~\cite{zhang2025videollama3}
& 0.3242 & 0.3578 & 0.5692
& 0.2380 & 0.2655 & 0.5519 & 0.1753 \\

\quad + PEP
& 0.4228 & 0.4550 & 0.5109
& 0.2909 & 0.3137 & 0.6324 & 0.1665 \\

\midrule

\rowcolor{sclaBlue}
\textbf{SCLA Avg. (Ours)}
& \textbf{0.4634}
& \textbf{0.4964}
& 0.6389
& \textbf{0.3445}
& \textbf{0.3549}
& \textbf{0.6566}
& \textbf{0.1335} \\

\bottomrule
\end{tabular}%
}
\vspace{-0.08in}
\caption{\textbf{Comparison with VLM baselines on Aff-Wild2~\cite{kollias2022abaw}.} VLM-only baselines predict emotions from descriptions of unlabeled support clips. + PEP denotes training-free calibration of frozen population predictors using VLM-inferred emotions. PEP-based results are averaged across five predictors and three seeds. B- denotes between-subject performance.}
\label{tab:vlm_prior_comparison}
\end{table}

\vspace{-1.5em}
\paragraph{AU-Based Affect Predictor.} For continuous affect estimation, we train a lightweight AU-based regression head $q_A$ using labeled data from the corresponding training split. The predictor remains frozen during SCLA training and inference. As described in Sec.~\ref{subsubsec:query_adapt} of the main paper, its predictions are averaged within each query block to obtain the AU-based affective reference in Eq.~\ref{eq:adaptation_reference}. This reference constructs the subject-specific affective anchor while preserving the temporal deviations predicted by PEP.

\subsection{Prompt Design}
\label{subsec:prompt_design}

For each support clip, we uniformly sample 16 frames in chronological order and provide them to the frozen Qwen3-VL-8B-Instruct model~\cite{bai2025qwen3vl} with a task-specific prompt. We use the \emph{Emotion + Behavior} prompt (third row under Continuous Affect in Tab.~\ref{tab:description_prompts}) for continuous affect estimation and the \emph{Emotion Evidence} prompt (first row
under Categorical Emotion in
Tab.~\ref{tab:description_prompts}) for categorical
emotion recognition. The model receives only
visual information, without audio, transcripts,
ground-truth labels, or participant identities.
Descriptions are generated deterministically
using greedy decoding, with a maximum of
256 generated tokens, and are treated as
model-derived behavioral observations rather
than ground-truth emotion annotations.

\subsection{Personalization Metrics}
\label{subsec:personalization_metrics}

\vspace{-0.5em}
\paragraph{Between- and Within-Subject Metrics.} Tab.~\ref{tab:personalization_metrics} provides the detailed formulations of between- and within-subject evaluation metrics. For continuous affect, B-PCC measures correlation across subject-level mean predictions, while W-PCC measures correlation across subject-centered observations. For categorical and ordinal affect, B-JSD compares subject-level emotion distributions, whereas W-JSD evaluates the query-level distribution errors, averaged within and then across subjects.

\vspace{-1.5em}
\paragraph{Correct-vs-Wrong Support Metrics.} Correct support consists of eligible observations from the query individual, while wrong support is sampled from another held-out individual. Both conditions use the same support size, query observations, model checkpoints, and personalization strength. We report the C--W performance difference, where positive values indicate that correct-subject support provides greater benefit.

\subsection{Computational Cost and Efficiency}
\label{subsec:efficiency}
The SCLA adapter introduces only 168--480
trainable parameters across the inspected
dataset configurations, consisting of a linear
hypernetwork and shared low-rank factors.
Support descriptions and text embeddings
are precomputed and cached for reuse across
predictors and support draws.
Personalization requires only support
aggregation, parameter generation, and
feed-forward query corrections, without
additional optimization at inference.
The computational costs of the frozen PEP
and feature extraction are separate from
the adapter overhead.

\section{Additional Evaluations}
\label{sec:additional_results}

\subsection{Within-Subject Analysis}
\label{subsec:within_subject_analysis} Tab.~\ref{tab:within_diagnostics_scla} shows the within-subject evaluation across all datasets and population predictors. For categorical and ordinal affect, SCLA reduces W-JSD in 34 of 35 model--task comparisons, indicating improved observation-level prediction accuracy. For continuous affect, W-PCC improves for all predictors on Werewolf-XL~\cite{zhang2023werewolf} and four of five predictors on IEMOCAP~\cite{busso2008iemocap}.   On Aff-Wild2~\cite{kollias2022abaw}, W-PCC decreases marginally, despite substantial improvements in B-PCC (Tab.~\ref{tab:diagnostics_scla}). This modest trade-off is reasonable given SCLA's primary objective of improving subject-specific affective calibration. By preserving the population predictor's temporal deviations within each query block, SCLA substantially improves between-subject calibration while largely maintaining within-subject affective dynamics.

\subsection{Comparison with VLM Baselines}
\label{subsec:vlm_comparison}
To investigate whether VLM-generated emotion information alone accounts for SCLA's improvements, we evaluate on two settings: VLM-based emotion prediction and VLM-guided PEP calibration on Aff-Wild2~\cite{kollias2022abaw} dataset.

\vspace{-1.5em}
\paragraph{VLM-Based Emotion Prediction.} We use Qwen3-VL~\cite{bai2025qwen3vl}, Emotion-LLaMA-v2~\cite{peng2026emotionllamav2}, and VideoLLaMA3~\cite{zhang2025videollama3} to generate descriptions from unlabeled support clips, using the same \emph{Emotion + Behavior} prompt for VA and \emph{Emotion Evidence} prompt for EXPR7 (Sec.~\ref{subsec:prompt_design}). Inspired by prior work on mapping generated responses to categorical emotion labels~\cite{lian2025affectgpt} and estimating valence and arousal from image descriptions~\cite{alrasheed2025evaluating}, we use a frozen Qwen2.5-3B-Instruct model~\cite{yang2025qwen25} to convert each description into VA scores in $[-1,1]$ or one of seven emotion categories. For each support set of $K=16$ clips, we average the VA scores or compute the empirical distribution of predicted emotion labels. These predictions are assigned to the corresponding queries without using a PEP or learned adaptation.

\vspace{-1.5em}
\paragraph{VLM-Guided PEP Calibration.} We further evaluate a training-free baseline that combines frozen PEP predictions with the same VLM-inferred emotion information. For VA, we shift the PEP's block-level prediction mean toward the inferred VA scores while preserving within-block temporal deviations. For EXPR7, we blend the PEP's class probabilities with the inferred emotion distribution. Calibration strengths are selected using training-side validation data. Both settings follow the same support/query protocol and three seeds as SCLA, without additional adapter training.

\vspace{-1.5em}
\paragraph{Results.} As shown in Tab.~\ref{tab:vlm_prior_comparison}, SCLA achieves the highest CCC and PCC for VA and the best performance across all EXPR7 metrics. Although Emotion-LLaMA-v2 alone achieves a slightly higher VA B-PCC, its overall prediction performance remains substantially below SCLA. VLM-guided PEP calibration generally improves overall prediction performance over VLM-only prediction, but does not match SCLA. These results suggest that directly using VLM-inferred emotion information is insufficient to reproduce the benefits of learned subject-specific adaptation.

\subsection{Subject-Specific Representation Analysis}
\label{subsec:subject_repre_ana}
To investigate whether SCLA generates consistent and distinguishable subject-specific representations, we analyze the personalization parameters produced by the trained hypernetwork (Sec.~\ref{subsubsec: scla_param} of the main paper). Specifically, we examine the rank-2 coefficients $\mathbf a_s$ and biases $\mathbf b_s$, and concatenating them for below experiments. We consider SCLA with AVF-MAE++~\cite{wu2025avfmae} as the PEP on Aff-Wild2~\cite{kollias2022abaw}, CREMA-D~\cite{cao2014cremad}, AVCAffe~\cite{sarkar2023avcaffe}, and Werewolf-XL~\cite{zhang2023werewolf}. All analyses use held-out subjects and frozen checkpoints without further training. IEMOCAP~\cite{busso2008iemocap} is excluded because each held-out fold contains only two subjects, limiting the analysis of subject separation.

\begin{figure}[t]
    \centering
    \includegraphics[width=\columnwidth]{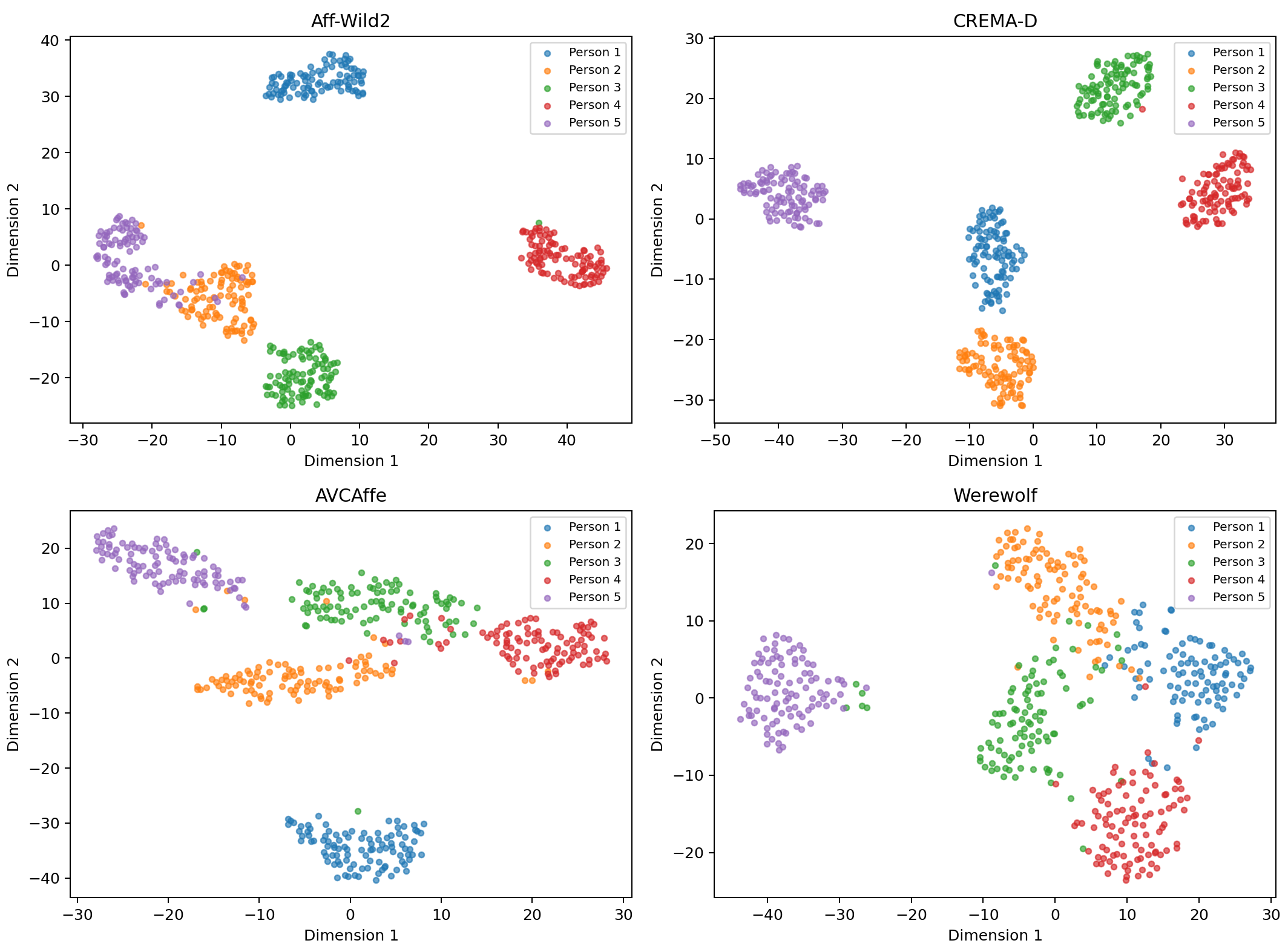}
    \vspace{-0.2in}
    \caption{\textbf{Visualization of Subject-Specific
    Personalization Parameters.} t-SNE~\cite{vanDerMaaten2008Visualizing} projections of the hypernetwork-generated parameters $[\mathbf a_s;\mathbf b_s]$ for five selected held-out subjects per dataset. Each subject contributes 100 support draws ($K=16$), with one point per draw. Colors distinguish subjects, and projections are fitted independently for each dataset.}
    \label{fig:subject_embeddings}
\end{figure}

\vspace{-1.6em}
\paragraph{Subject Embeddings Visualization.} For each of five selected held-out subjects per dataset, we independently sample 100 support sets of $K=16$ unlabeled clips and visualize the corresponding concatenated parameters $[\mathbf a_s;\mathbf b_s]$ using t-SNE~\cite{vanDerMaaten2008Visualizing}. As shown in Fig.~\ref{fig:subject_embeddings}, parameters from the same subject generally form compact clusters, while those from different subjects are largely separated.
This illustrates the consistency and
distinctiveness of SCLA's generated parameters
across varying support observations.

\begin{figure}[t]
    \centering
    \includegraphics[width=\columnwidth]{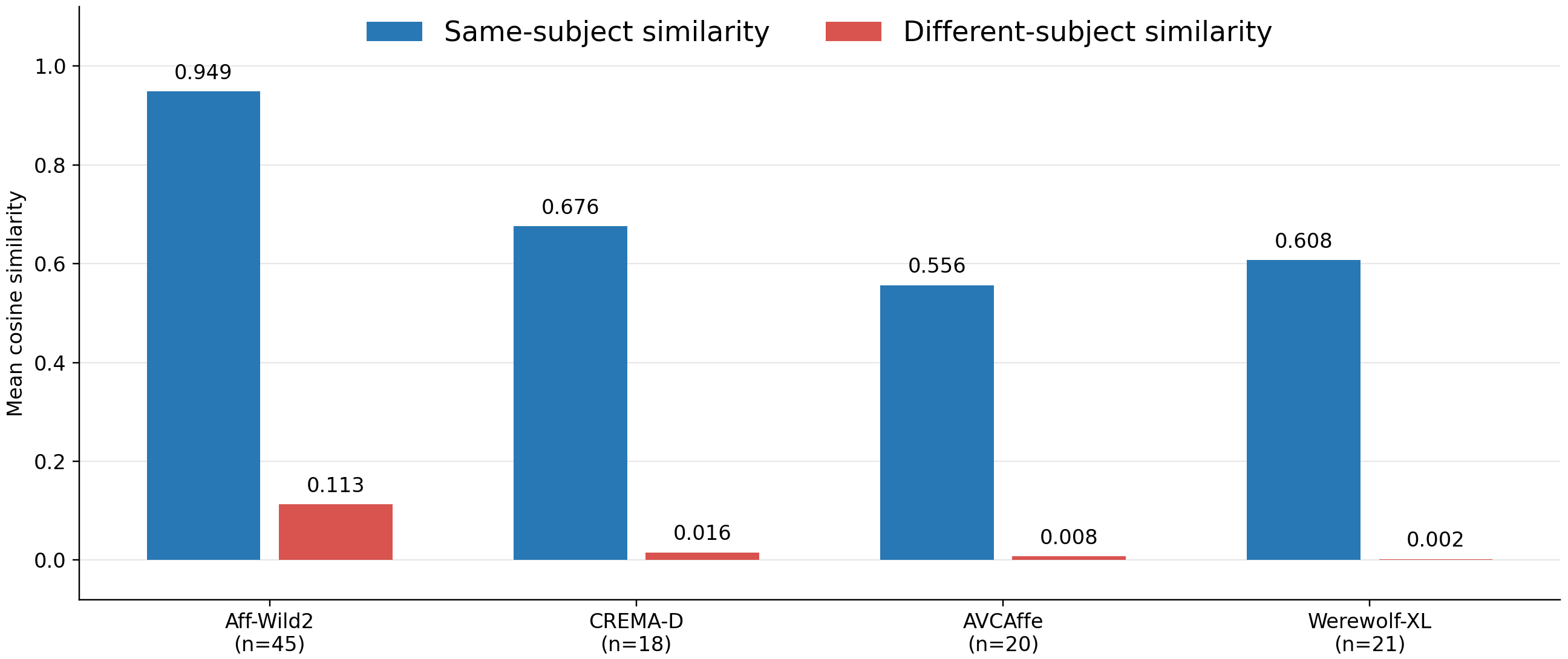}
    \vspace{-0.2in}
    \caption{\textbf{Subject-Specific Parameter Similarity.} Mean cosine similarity of concatenated hypernetwork outputs $[\mathbf a_s;\mathbf b_s]$. Same-subject similarities exceed different-subject similarities across all four datasets.}
    \label{fig:subject_similarity}
\end{figure}

\vspace{-1.6em}
\paragraph{Subject Embedding Similarity.} We further quantify parameter consistency using cosine similarity of $[\mathbf a_s;\mathbf b_s]$. For each held-out subject, we use five inference support draws and standardize the resulting parameters using training-set statistics. Same-subject similarity compares parameters from different support draws of the same individual, whereas different-subject similarity compares parameters across individuals, with equal subject weighting. As shown in Fig.~\ref{fig:subject_similarity}, same-subject similarity exceeds different-subject similarity across all four datasets. Furthermore, same-subject similarity exceeds different-subject similarity for 100\%, 100\%, 95\%, and 90.5\% of evaluated subjects on Aff-Wild2~\cite{kollias2022abaw}, CREMA-D~\cite{cao2014cremad}, AVCAffe~\cite{sarkar2023avcaffe}, and Werewolf-XL~\cite{zhang2023werewolf}, respectively. These results provide quantitative evidence that SCLA generates consistent and subject-distinctive personalization parameters.

\begin{table}[t]
\centering
\resizebox{\columnwidth}{!}{
\begin{tabular}{c|ccc|ccc}
\toprule
& \multicolumn{3}{c|}{VA}
& \multicolumn{3}{c}{EXPR7} \\
\cmidrule(lr){2-4}
\cmidrule(lr){5-7}
PCA
& PCC $\uparrow$
& B-PCC $\uparrow$
& C-W (\%) $\uparrow$
& F1 $\uparrow$
& B-JSD $\downarrow$
& C-W (\%) $\uparrow$ \\
\midrule
4
& \textbf{0.4990} & 0.6299 & \textbf{+8.91}
& 0.2836 & 0.1734 & +3.81 \\
8
& 0.4641 & 0.5439 & +3.53
& 0.2934 & 0.1744 & +5.49 \\

\rowcolor{sclaBlue}
\textbf{16}
& 0.4964 & \textbf{0.6389}
& +7.89 &
\textbf{0.3445} & \textbf{0.1335}
& \textbf{+9.19} \\

32
& 0.4741 & 0.5713 & +7.37
& 0.2987 & 0.1803 & +7.07 \\
64
& 0.4680 & 0.5621 & +5.02
& 0.3061 & 0.1864 & +6.33 \\
128
& 0.4649 & 0.5657 & +4.59
& 0.2914 & 0.1798 & +6.56 \\
256
& 0.4651 & 0.5801 & +5.64
& 0.3035 & 0.1726 & +5.50 \\
No PCA
& 0.4663 & 0.5516 & +5.74
& 0.3006 & 0.1788 & +6.82 \\
\bottomrule
\end{tabular}
}
\vspace{-0.08in}
\caption{\textbf{Effect of PCA dimensionality on Aff-Wild2~\cite{kollias2022abaw}.} B- denotes between-subject metric, and C-W denotes the correct-versus-wrong subject support difference in \%. $\uparrow$ means higher is better while $\downarrow$ means lower is better. Best results are bolded, and the blue row highlights the default dimensionality.}
\label{tab:pca_ablation}
\end{table}

\begin{table}[t]
\centering
\resizebox{\columnwidth}{!}{
\begin{tabular}{l|ccc}
\toprule
\multicolumn{4}{l}{Continuous Affect (VA)} \\
\midrule
Prompt Focus
& PCC $\uparrow$
& B-PCC $\uparrow$
& C-W (\%) $\uparrow$ \\
\midrule
Emotion
& 0.4787 & 0.5746 & +5.64 \\
Behavior
& 0.4832
& 0.6027
& \textbf{+8.13} \\

\rowcolor{sclaBlue}
\textbf{Emotion + Behavior}
& \textbf{0.4964} & \textbf{0.6389} & +7.89 \\

\midrule
\multicolumn{4}{l}{Categorical Emotion (EXPR7)} \\
\midrule
Prompt Focus
& Macro-F1 $\uparrow$
& B-JSD $\downarrow$
& C-W (\%) $\uparrow$ \\
\midrule

\rowcolor{sclaBlue}
\textbf{Emotion Evidence}
& \textbf{0.3445} & \textbf{0.1335} & \textbf{+9.19} \\

Facial Actions
& 0.2931 & 0.1666 & +4.04 \\
Temporal
& 0.2803 & 0.1688 & +4.53 \\
\bottomrule
\end{tabular}
}
\vspace{-0.08in}
\caption{\textbf{Effect of description prompts on Aff-Wild2~\cite{kollias2022abaw}.} Results are averaged across five PEPs and three seeds. B- denotes between-subject performance, and C-W denotes correct-versus-wrong subject support difference in percentage points. $\uparrow$ means higher is better while $\downarrow$ means lower is better. Best results are bolded within each task, and blue rows highlight the default prompts.}
\label{tab:description_prompt_ablation}
\end{table}

\section{More Ablation Results}
\label{sec:ablation}

\subsection{Behavioral Profile Representations}
\label{subsec:behavioral_profile_representations}

\vspace{-0.4em}
\paragraph{Effect of Profile Dimensionality.} We investigate the effect of PCA dimensionality on the support behavioral profile by varying the number of principal components from 4 to 256, while also evaluating the original 1024-dimensional profile without PCA. Results are averaged across five PEPs on Aff-Wild2~\cite{kollias2022abaw}.  As shown in Tab.~\ref{tab:pca_ablation}, 16 components provide a favorable balance across both tasks, achieving the highest VA B-PCC and the best performance across all EXPR7 metrics. Increasing the dimensionality beyond 16 provides no consistent improvements. Positive C--W differences across all settings indicate that correct-subject support remains beneficial.

\vspace{-1.4em}
\paragraph{Effect of Description Prompts.} We investigate the effect of description prompts on the behavioral profile using six variants with different focuses, as detailed in Table~\ref{tab:description_prompts}. Results are averaged across five PEPs on Aff-Wild2~\cite{kollias2022abaw}. As shown in Tab.~\ref{tab:description_prompt_ablation}, combining emotion interpretation with observable behavior achieves the highest PCC and B-PCC for VA, while maintaining a C--W difference comparable to that of the behavior-only prompt. For EXPR7, the emotion-evidence prompt consistently outperforms the alternatives across all three metrics. These results suggest that continuous affect personalization benefits from combining affective interpretation with observable behavior, whereas categorical emotion benefits from descriptions that emphasize evidence supporting specific emotion categories. Nevertheless, all prompt variants maintain positive C--W differences, indicating that subject-specific information can be extracted across different description strategies.

\begin{table}[t]
\centering
\resizebox{\columnwidth}{!}{
\begin{tabular}{l|ccc}
\toprule
\multicolumn{4}{l}{Continuous Affect (VA)} \\
\midrule
Ablation Method
& PCC $\uparrow$
& B-PCC $\uparrow$
& C-W (\%) $\uparrow$ \\
\midrule
PEP-only
& 0.4192 & 0.4417 & +0.00 \\
Bias-only
& 0.4918 & 0.6303 & \textbf{+8.92} \\
Low-rank-only
& 0.4866 & 0.6093 & +5.27 \\
\rowcolor{sclaBlue}
\textbf{SCLA (Ours)}
& \textbf{0.4964} & \textbf{0.6389} & +7.89 \\

\midrule
\multicolumn{4}{l}{Categorical Emotion (EXPR7)} \\
\midrule
Ablation Method
& Macro-F1 $\uparrow$
& B-JSD $\downarrow$
& C-W (\%) $\uparrow$ \\
\midrule
PEP-only
& 0.2731 & 0.1716 & +0.00 \\
Bias-only
& 0.3358 & 0.1358 & +8.51 \\
Low-rank-only
& 0.3087 & 0.1469 & +2.34 \\
\rowcolor{sclaBlue}
\textbf{SCLA (Ours)}
& \textbf{0.3445} & \textbf{0.1335}
& \textbf{+9.19} \\
\bottomrule
\end{tabular}
}
\vspace{-0.08in}
\caption{\textbf{Contribution of adapter components on Aff-Wild2~\cite{kollias2022abaw}.} Results are averaged across five PEPs and three seeds. B- denotes between-subject performance, and C-W denotes the correct-versus-wrong subject support difference in percentage points. $\uparrow$ means higher is better while $\downarrow$ means lower is better. Best results are bolded, and the blue row highlights the default dimensionality.}
\label{tab:adapter_components}
\end{table}

\begin{table}[t]
\centering
\resizebox{\columnwidth}{!}{
\begin{tabular}{c|ccc|ccc}
\toprule
& \multicolumn{3}{c|}{VA}
& \multicolumn{3}{c}{EXPR7} \\
\cmidrule(lr){2-4}
\cmidrule(lr){5-7}
Rank
& PCC $\uparrow$
& B-PCC $\uparrow$
& C-W $\uparrow$
& F1 $\uparrow$
& B-JSD $\downarrow$
& C-W $\uparrow$ \\
\midrule
1
& 0.4775 & 0.5670 & +6.31
& 0.3056 & 0.1696 & +6.61 \\

\rowcolor{sclaBlue}
\textbf{2}
& \textbf{0.4964} & \textbf{0.6389} & \textbf{+7.89}
& \textbf{0.3445} & \textbf{0.1335} & \textbf{+9.19} \\

4
& 0.4842 & 0.5932
& +6.41
& 0.3087 & 0.1755 & +6.46 \\

8
& 0.4643 & 0.5401 & +3.26
& 0.2919 & 0.1774 & +5.98 \\
\bottomrule
\end{tabular}
}
\vspace{-0.08in}
\caption{\textbf{Effect of adapter rank on Aff-Wild2~\cite{kollias2022abaw}.} Results are averaged across five PEPs and three seeds. B- denotes between-subject performance, and C-W denotes the correct-versus-wrong subject support difference in percentage points. $\uparrow$ means higher is better while $\downarrow$ means lower is better. Best results are bolded, and the blue row highlights the default rank.}
\label{tab:rank_ablation}
\end{table}

\subsection{Low-Rank Adapter Design}
\label{subsec:low_rank_adapter_design}
\vspace{-0.5em}
\paragraph{Contribution of Adapter Components.} We investigate the contributions of the subject-specific bias and low-rank interaction by comparing four variants: (1) \emph{PEP-only}, without personalization; (2) \emph{Bias-only}, using the support-conditioned bias without the query-dependent low-rank correction; (3) \emph{Low-rank-only}, using the query-dependent low-rank correction without the support-conditioned bias; and (4) \emph{SCLA (Ours)}, combining both components. Results are averaged across five PEPs on Aff-Wild2~\cite{kollias2022abaw}. As shown in Tab.~\ref{tab:adapter_components}, SCLA achieves the highest overall prediction and between-subject performance for both tasks, as well as the highest C--W for EXPR7. Although Bias-only achieves a slightly higher C--W for VA, combining both components improves overall prediction and calibration. These findings suggest that the bias captures subject-specific affective tendencies, while
the low-rank interaction provides complementary
query-dependent corrections.

\vspace{-1.4em}
\paragraph{Effect of Adapter Rank.} We investigate the effect of adapter rank by varying the rank from 1 to 8 on Aff-Wild2~\cite{kollias2022abaw}, with results averaged across five PEPs. As shown in Tab.~\ref{tab:rank_ablation}, rank 2 achieves the best performance across all evaluated metrics for both VA and EXPR7. Increasing the rank beyond 2 does not improve performance, suggesting that additional adaptation capacity is unnecessary for these tasks. These results support the use of a compact rank-2 adapter for effective subject-specific calibration.

\begin{table}[t]
\centering
\resizebox{\columnwidth}{!}{
\begin{tabular}{c|ccc|ccc}
\toprule
& \multicolumn{3}{c|}{VA}
& \multicolumn{3}{c}{EXPR7} \\
\cmidrule(lr){2-4}
\cmidrule(lr){5-7}
$K$
& PCC $\uparrow$
& B-PCC $\uparrow$
& C-W (\%) $\uparrow$
& F1 $\uparrow$
& B-JSD $\downarrow$
& C-W (\%) $\uparrow$ \\
\midrule
1
& 0.4667 & 0.5708 & +2.82
& 0.2812 & 0.1638 & +3.20 \\

4
& 0.4757 & 0.5797 & +4.33
& 0.3091 & 0.1606
& +7.01 \\

8
& 0.4739 & 0.5656 & +4.53
& 0.3041 & 0.1626 & +6.38 \\

\rowcolor{sclaBlue}
\textbf{16}
& \textbf{0.4964} & \textbf{0.6389} & \textbf{+7.89}
& \textbf{0.3445} & \textbf{0.1335}
& \textbf{+9.19} \\
\bottomrule
\end{tabular}
}
\vspace{-0.08in}
\caption{\textbf{Effect of support set size on Aff-Wild2~\cite{kollias2022abaw}.} Results are averaged across five PEPs and three seeds. B- denotes between-subject performance, and C-W denotes the correct-versus-wrong subject support difference in percentage points. $\uparrow$ means higher is better while $\downarrow$ means lower is better. Best results are bolded, and the blue row highlights the default support size.}
\label{tab:support_size_ablation}
\end{table}

\begin{table*}[t]
\centering
\footnotesize
\setlength{\tabcolsep}{6pt}
\renewcommand{\arraystretch}{1.15}

\begin{tabular}{
>{\RaggedRight\arraybackslash}p{0.17\textwidth}
>{\RaggedRight\arraybackslash}p{0.78\textwidth}
}
\toprule
\textbf{Prompt Focus} & \textbf{Description Text} \\
\midrule

\multicolumn{2}{l}{\textbf{Continuous Affect}} \\
\cmidrule(lr){1-2}
\textbf{Emotion}
&
Analyze the person's \textcolor{red}{emotional state} in this video. Identify the \uline{\textcolor{red}{primary emotion}} and any \textcolor{red}{secondary or mixed emotions} using open-vocabulary emotion terms. Describe the \textcolor{red}{emotional intensity}, including \textcolor{red}{emotional intensity}, \textcolor{red}{valence}, \textcolor{red}{arousal}, \textcolor{red}{dominance}. If the evidence is uncertain or mixed, state that explicitly. Briefly explain which visible behaviors support the interpretation. Do not describe identity, age, gender, ethnicity, clothing, hairstyle, accessories, or background. Respond in one concise paragraph of about 60--100 words.
\\
\cmidrule(lr){1-2}
\textbf{Behavior}
&
Analyze the person's \uline{\textcolor{red}{observable affect-related behavior}} in this video. Focus on \textcolor{red}{facial expression}, eyebrows, eyes and gaze, mouth movement, facial tension, head pose and movement, and upper-body behavior when visible. Describe how these cues \uline{\textcolor{red}{change over time}} and whether the expression is subtle, restrained, neutral, animated, or intense. Avoid identity and irrelevant appearance or background details. \uline{Do not force an emotion label}; if appropriate, briefly state the emotion or emotions most consistent with the observed behavior. Respond in one concise paragraph of about 60--100 words.
\\
\cmidrule(lr){1-2}
\textbf{Emotion + Behavior}
&
Analyze the person's \uline{\textcolor{red}{emotional state and observable affective behavior}} in this video. Identify the \textcolor{red}{primary emotion} and any \textcolor{red}{secondary or mixed emotions} using open-vocabulary terms. Describe \textcolor{red}{emotional intensity}, including \textcolor{red}{valence}, \textcolor{red}{arousal}, \textcolor{red}{dominance}, or uncertainty. Explain the \textcolor{red}{visible evidence} from facial expression, eyebrows, eyes or gaze, mouth behavior, facial tension, head movement, and upper-body behavior when visible. Describe meaningful changes over time and whether the expression is subtle, restrained, neutral, animated, or intense. Do not describe identity or irrelevant appearance/background information. Respond in one concise paragraph of about 60--100 words.
\\

\midrule
\multicolumn{2}{l}{\textbf{Categorical Emotion}} \\
\cmidrule(lr){1-2}

\textbf{Emotion Evidence}
&
Determine which \uline{\textcolor{red}{emotion categories}} best match the person's visible behavior in this video. State the \textcolor{red}{most likely category} and, when the evidence is ambiguous, one or two plausible alternatives. Focus on the facial and behavioral evidence that helps \uline{\textcolor{red}{distinguish the candidate categories}} from one another, such as eyebrow configuration, eye openness, gaze, nose movement, lip shape, mouth opening, jaw position, facial tension, and head movement. Do not rely mainly on generic \textcolor{red}{valence or arousal} descriptions. If the evidence is weak or mixed, say so explicitly. Do not describe identity or irrelevant appearance/background information. Respond in one concise paragraph of about 50--80 words.
\\
\cmidrule(lr){1-2}
\textbf{Facial Actions}
&
Describe the \uline{\textcolor{red}{observable facial actions}} that are most useful for distinguishing emotion categories in this video. Pay particular attention to eyebrow raising or lowering, eye widening or narrowing, gaze changes, nose wrinkling, lip-corner movement, lip pressing or stretching, mouth opening, jaw movement, facial tension, head movement, and how these cues change over time. Emphasize \uline{\textcolor{red}{concrete visible actions}} rather than broad affect words. Briefly note which emotion categories these visual cues could help distinguish, but do not force a category when the evidence is unclear. Respond in one concise paragraph of about 50--80 words.
\\
\cmidrule(lr){1-2}

\textbf{Temporal}
&
Identify the most likely emotion category expressed in the video and describe how the \redblackuline{most discriminative facial cues develop over time}. Explain whether key cues \redblackuline{emerge, strengthen, peak, persist, weaken, or disappear}. If multiple categories are plausible, state the main alternatives and explain which visible cues favor one interpretation over another. Focus on \textcolor{red}{facial actions and temporal evidence} rather than generic valence/arousal. State uncertainty when appropriate. Respond in one concise paragraph of about 60--90 words.
\\

\bottomrule
\end{tabular}
\vspace{-0.1in}
\caption{\textbf{Description prompts evaluated in the ablation.} The prompts are grouped by their intended focus on continuous affect or categorical emotion. Red text highlights emotion- and behavior-related terms, and black underlines emphasize the distinguishing instructions.}
\label{tab:description_prompts}
\end{table*}

\subsection{Support Set Size}
\label{subsec:support_size} We investigate the effect of support set size by varying the number of unlabeled support clips $K \in \{1,4,8,16\}$ on Aff-Wild2~\cite{kollias2022abaw}, with results averaged across all PEPs. As shown in Tab.~\ref{tab:support_size_ablation}, larger support sets generally improve subject-specific calibration, although the gains are not strictly monotonic. Using $K=16$ achieves the best performance across all evaluated metrics for both tasks. Positive C--W differences at every support size indicate that even a single unlabeled observation can provide useful subject-specific information. These results suggest that additional support observations help construct more representative behavioral profiles.